\documentclass[lettersize,journal]{IEEEtran}

\usepackage{xspace}             
\usepackage{amsmath,amsfonts}   
\usepackage{algorithmic}
\usepackage{algorithm}
\usepackage{array}
\usepackage[caption=false,font=normalsize,labelfont=sf,textfont=sf]{subfig}
\usepackage{textcomp}
\usepackage{stfloats}
\usepackage{url}
\usepackage{verbatim}
\usepackage{graphicx}
\usepackage{cite}

\usepackage{xcolor}
\usepackage[dvipsnames]{xcolor}

\usepackage{overpic}     
\usepackage{multirow}   
\usepackage{multicol}    
\usepackage{colortbl}    
\usepackage{booktabs}    
\usepackage[colorlinks=true,linkcolor=blue,citecolor=blue,urlcolor=blue]{hyperref}
\usepackage[capitalize]{cleveref}
\usepackage{tikz,xcolor,hyperref}
\definecolor{lime}{HTML}{A6CE39}
\DeclareRobustCommand{\orcidicon}{%
    \begin{tikzpicture}
    \draw[lime, fill=lime] (0,0) 
    circle [radius=0.16] 
    node[white] {{\fontfamily{qag}\selectfont \tiny ID}};    \draw[white, fill=white] (-0.0625,0.095) 
    circle [radius=0.007];    \end{tikzpicture}
    \hspace{-2mm}}
\foreach \x in {A, ..., Z}{%
    \expandafter\xdef\csname orcid\x\endcsname{\noexpand\href{https://orcid.org/\csname orcidauthor\x\endcsname}{\noexpand\orcidicon}}
    }
\makeatletter
\def\onedot{\ifx\@let@token.\else.\null\fi\xspace}
\makeatother

\definecolor{picred}{RGB}{153,34,46}
\definecolor{modifiedorange}{RGB}{255,140,0} 

\definecolor{modifiedblue}{RGB}{64,120,192}

\begin{document}

\bstctlcite{BSTcontrol}

\title{
Infrared Small Target Tracking under Arbitrary One-to-Many Separation
}

\author{
Fei Feng, 
Xiangbo Shu,~\IEEEmembership{Senior~Member,~IEEE}, 
Binqian Xu, 
Boyang Li, 
Weidong Sheng, \\ 
Kehua Guo,
Yimian Dai,~\IEEEmembership{Member,~IEEE}


\thanks{
This work was supported by the National Science Foundation of China (No. 62301261, 
    No. 62225604, 
    No. 62472443, 
    No. U24A20330, 
    No. 62361166670), 
the Tianjin Natural Science Foundation Project (No. 25JCQNJC01370), 
the Shenzhen Science and Technology Program (No. JCYJ20240813114237048), 
the Fundamental Research Funds for the Central Universities (No. 070-63253217), 
and the Supercomputing Center of Nankai University (NKSC).
\textit{(Corresponding authors: Xiangbo Shu and Yimian Dai).}

Fei Feng, Xiangbo Shu, Binqian Xu are with the School of Computer Science and Engineering, Nanjing University of Science and Technology, Nanjing 210094, China. (e-mail: \{feifeng, shuxb\}@njust.edu.cn, xubinq11@gmail.com).

Boyang Li, Weidong Sheng are with the College of Electronic Science and Technology, National University of Defense Technology, Changsha 410073, China. (e-mail: \{shengweidong, liboyang20\}@nudt.edu.cn).

Kehua Guo is with School of Computer Science and Engineering, Central South University, Changsha 410083, China.
    (e-mail: \href{mailto:guokehua@csu.edu.cn}{guokehua@csu.edu.cn}).

Yimian Dai is with VCIP, College of Computer Science, Nankai University Tianjin 300071, China (e-mail: \ yimian.dai@nankai.edu.cn).

}}

\markboth{IEEE TRANSACTIONS ON GEOSCIENCE AND REMOTE SENSING,~Vol.~X, No.~X, 2026}%
{feng \MakeLowercase{\textit{et al.}}: XXXXXXX}

\maketitle




\begin{abstract}  

In infrared space surveillance, a single target may separate into an unknown number of child targets. However, existing multi-object tracking methods typically rely on one-to-one association or are restricted to fixed one-to-two separation, limiting their ability to handle arbitrary One-to-Many separation events. We therefore formulate and investigate the problem of arbitrary One-to-Many separation tracking for dim infrared small targets, which requires identifying separation events and recovering associations between a main trajectory and multiple child trajectories without prespecifying the number of child targets. To support this investigation, we construct two simulated separation-tracking datasets, SepTrackLA and SepTrackDS, covering low-altitude and deep-space backgrounds, respectively. We also introduce a new evaluation metric, Separation Determination Probability Accuracy, to quantify the proportion of correctly recovered child trajectories within each separation event. Building on this formulation, we propose SepTracker, a separation-aware tracking method incorporating a Dynamic Adaptive Grouping Inference Strategy. Based on same-parent affinities between detections, this strategy adaptively identifies groups of child targets originating from the same parent, enabling variable-cardinality grouping and separation event modeling. Furthermore, we introduce a Dual-space Soft Hyperedge Aggregation module comprising two complementary branches: a node-centered soft hyperedge aggregation branch that models local structures among same-parent child targets within each batch, and a prototype-centered semantic aggregation branch that introduces a learnable prototype bank to provide global semantic constraints on same-parent target representations across batches. Experimental results demonstrate that SepTracker achieves improved separation identification and trajectory tracking performance in arbitrary One-to-Many scenarios, validating its effectiveness in both low-altitude and deep-space settings.
Our code and model will be released at \url{https://github.com/feifeng3989/SepTracker}

\end{abstract}

\begin{IEEEkeywords}
	infrared small target, arbitrary One-to-Many separation, multi-object tracking, Dynamic Adaptive Grouping Inference Strategy, Dual-space Soft Hyperedge Aggregation.	
\end{IEEEkeywords}

\section{Introduction}
\label{sec:intro}

\begin{figure}[htbp]
\centering
\includegraphics[width=.48\textwidth]{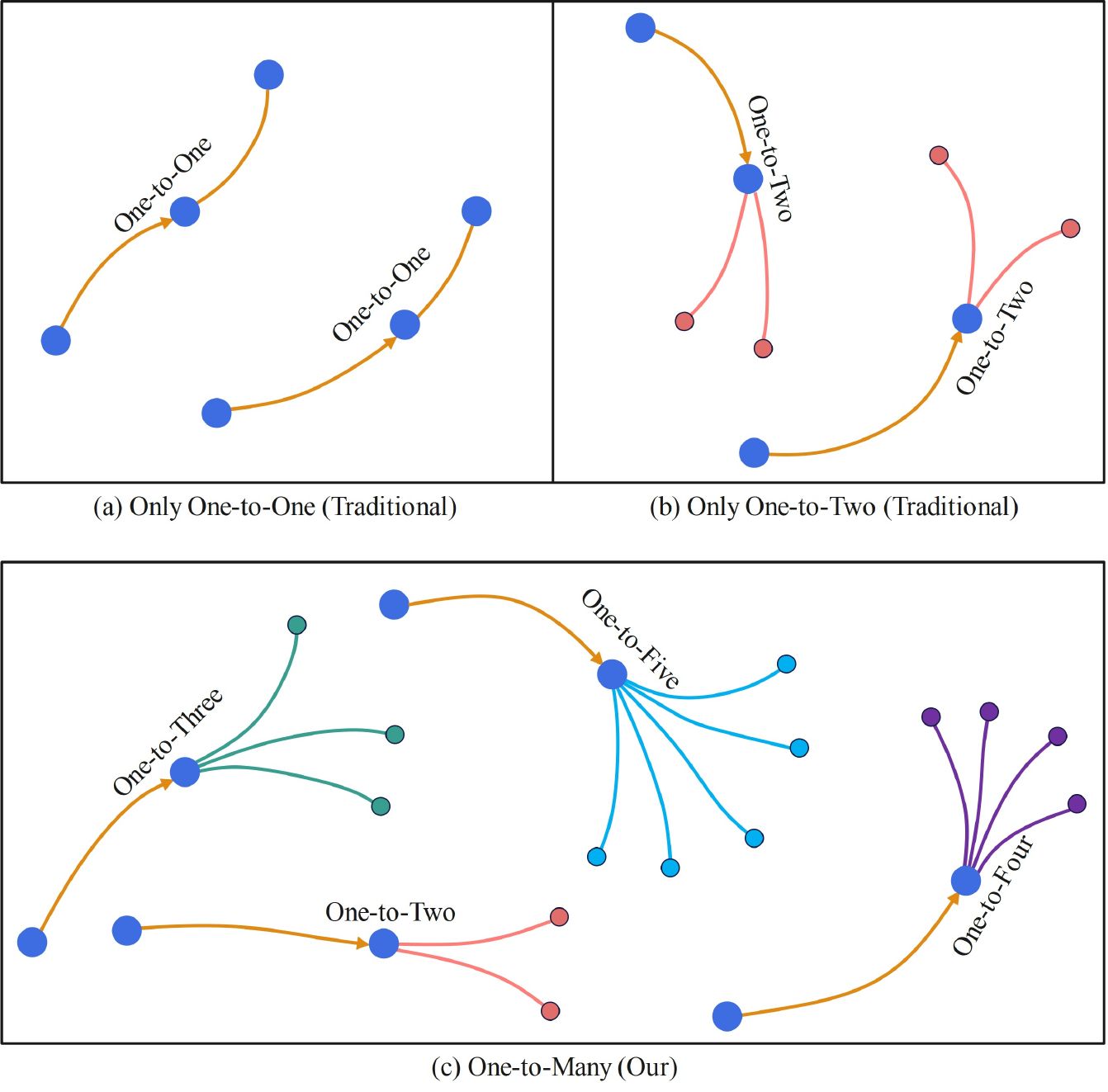}
\caption{Comparison of the applicable scenarios of different target-tracking frameworks. (a) Most existing MOT methods are applicable only to conventional tracking scenarios in which targets remain intact and do not separate. (b) ScatterNet\cite{hu2024multi} considers only fixed One-to-Two separation and therefore has difficulty handling scenes with an unknown separation scale. (c) The proposed SepTracker uniformly models and tracks arbitrary One-to-Many separation events without prespecifying the separation scale.}

\label{fig:motivation}
\end{figure}

\IEEEPARstart{I}{n} space situational awareness and surveillance, the detection and tracking of dim infrared small targets can provide important observations and trajectory information for collision warning, debris evolution analysis, and orbital safety assessment~\cite{hong2025multi},~\cite{ma2025wavelet},~\cite{cheng2026state},~\cite{zhang2024irsam},~\cite{zhang2022isnet},~\cite{yuan2020self}. Infrared imaging uses the thermal radiation emitted by targets to support long-range observations under varying visible-light illumination conditions~\cite{li2025specdetr},~\cite{duan2025semi},~\cite{wu2026comprehensive},~\cite{cheng2025lightweight}, motivating research on small target detection and tracking in infrared video sequences~\cite{kou2023infrared},~\cite{kazemi2024orbit},~\cite{duan2024triple},~\cite{deng2025cspenet},~\cite{zhang2022rkformer},~\cite{zhang2022exploring}.

Space targets may undergo arbitrary one-to-many separation during operation. For example, during rocket staging, multi-satellite deployment from a launch vehicle, structural disintegration, or collision-induced fragmentation, a single target may separate into a variable number of child targets within a short period. These child targets subsequently follow their respective trajectories. In this paper, the trajectory of a target before separation is referred to as the main track, and the trajectory of each resulting child target is referred to as a child track. The main track and its associated child tracks form a temporally evolving parent–child trajectory hierarchy, as shown in ~\cref{fig:motivation}(c)~\cite{hussain2025space},~\cite{mu2024autonomous}. The central problem addressed in this paper is how to accurately identify separation events, determine their cardinalities, and recover and continuously maintain the associations between a main track and multiple homologous child tracks without prespecifying the number of child targets. Addressing this problem can provide trajectory information to support subsequent debris evolution analysis and collision risk assessment~\cite{dai2021asymmetric},~\cite{wu2025sparsity},~\cite{xiong2025drpca}.

However, most existing multi-object tracking (MOT)~\cite{liu2023robust},~\cite{hassan2024multi},~\cite{yuan2023active},~\cite{yuan2022aligned} methods are designed for conventional scenarios and generally assume that target tracks remain continuous without separation(e.g., see~\cref{fig:motivation}(a)) or consider only a fixed One-to-Two pattern(e.g., see~\cref{fig:motivation}(b))~\cite{hu2024multi}. Conventional MOT relies on One-to-One ``single-track--single-detection'' association and therefore lacks the ability to determine track separation structurally and recover relationships among homologous child tracks. Although methods designed for One-to-Two separation introduce grouping and parent--child association mechanisms, they rely on the strong prior assumption that each separation produces exactly two child targets. They therefore cannot be naturally extended to arbitrary One-to-Many scenarios in which the separation scale is unknown and variable. Explicitly representing the hierarchical topology between a main track and multiple homologous child tracks and recovering the complete evolution from one track into multiple child tracks thus remain key challenges in the separation tracking of dim infrared small targets.

To investigate this problem, we introduce a new separation-aware tracking task for dim infrared small targets undergoing arbitrary One-to-Many separation. Unlike conventional MOT, which outputs only target tracks, the proposed task must also recover the hierarchical evolution between a main track and multiple homologous child tracks. Specifically, during inference, it must identify the time and scale of a separation event and model the dynamic process by which a single main track evolves into multiple child tracks. For this task, we construct the low-altitude infrared dataset SepTrackLA and the deep-space infrared dataset SepTrackDS. During motion, every main track in both datasets randomly separates into 2-5 child tracks, and each annotation contains both a main-track identifier and a child-track identifier. We further propose Separation Determination Probability Accuracy (SDPA), which measures the proportion of child tracks correctly recovered in each separation event and provides a more fine-grained basis for modeling and evaluating arbitrary One-to-Many separation.

For this new task, we propose SepTracker, a separation-aware multi-object tracking method. First, the proposed Dynamic Adaptive Grouping Inference Strategy (DAGIS) performs variable-scale homologous grouping through threshold screening and connected-component extraction from a detection--detection homologous affinity matrix, thereby identifying groups of homologous child targets without prespecifying their number. Second, the proposed Dual-space Soft Hyperedge Aggregation (D-SHA) consists of two complementary branches. Node-centered Soft Hyperedge Aggregation (Node-SHA) constructs local soft hyperedges from the Top-$k$ affinities among detection nodes in the current batch and aggregates local structural information through two-stage ``node--soft-hyperedge--node'' propagation. Prototype-centered Semantic Aggregation (Proto-SA) introduces cross-batch learnable semantic prototypes and enhances global semantic consistency through node--prototype soft assignment and propagation. The two branches are combined by adaptive gated fusion to produce detection features that are both locally structure-aware and globally semantically stable. 

The main contributions of this work 
are as follows:
\begin{itemize}
  \item \textbf{New Task.} 
    We formulate the new problem of arbitrary one-to-many separation tracking for dim infrared small targets, defining the requirements for parent–child trajectory association when the number of child targets is unknown. We also construct simulated datasets with low-altitude and deep-space backgrounds and introduce a fine-grained separation evaluation metric, establishing a benchmark for this task.

  \item \textbf{New Method.} 
    We propose SepTracker, a separation-aware multi-object tracking method that adaptively models the hierarchical relationship between a main track and multiple homologous child tracks without prespecifying the separation scale, enabling explicit representation and stable tracking of arbitrary One-to-Many separation events.
    
  \item \textbf{Key Mechanisms.}
  We propose DAGIS for variable-scale homologous grouping inference and D-SHA, consisting of Node-SHA and Proto-SA, to jointly enhance local structure in the current frame and global semantic consistency across batches. Their adaptive fusion improves the robustness of separation determination and track association.

\end{itemize}

\section{Related Work}
\label{sec:related_work}

MOT aims to estimate simultaneously the temporal locations and identities of multiple targets in a video sequence~\cite{amosa2023multi},~\cite{zhang2023bidirectional},~\cite{rakai2022data} and is a key task in intelligent surveillance, autonomous driving, behavior analysis, aerospace remote sensing, and other fields~\cite{wang2025continuous},~\cite{fan2025all},~\cite{liu2021robust},~\cite{li2025visual}. Existing methods mainly fall into two categories: Tracking-by-Detection (TBD) and Joint Detection and Tracking (JDT)~\cite{guan2025multi}.

\subsection{Tracking-by-Detection}

TBD methods first use a detector to generate candidate boxes in each frame~\cite{feng2024improved} and then establish matches between adjacent frames through a data-association strategy, thereby forming continuous tracks. Classical TBD methods generally rely on explicit motion models (e.g., Kalman filtering~\cite{julier1997new}), such as the Kalman filter, for state prediction and combine these models with minimum-cost matching algorithms, such as the Hungarian algorithm~\cite{mills2007dynamic} or minimum-cost flow~\cite{kovacs2015minimum}, to perform data association.

SORT is a representative TBD method. Bewley et al.~\cite{bewley2016simple} used a Kalman filter to predict target states and employed IoU as the matching cost for inter-frame association. For extremely crowded scenes with frequent occlusion, Stadler et al.~\cite{stadler2021performance} combined the dense detector CrowdDet with a Kalman filter and proposed CrowdTrack, improving track stability and continuity under heavy occlusion. To address high noise and observation uncertainty, Larsen et al.~\cite{larsen2024base} designed Single Hypothesis Tracking based on probabilistic gating and Bayesian estimation, enhancing robustness in complex observation environments. Huang et al.~\cite{huang2024exploring} further introduced a Mamba architecture into the ByteTrack framework to model nonlinear motion, thereby more closely integrating state-space modeling with deep feature extraction. Overall, TBD methods have simple structures and high efficiency, but their performance depends heavily on the external detector. When targets are severely occluded, the signal-to-noise ratio is extremely low, or the background changes rapidly, detection instability propagates directly to the association stage, causing identity switches and track fragmentation.

Moreover, conventional TBD methods generally center on One-to-One association and assume that targets do not separate. The few studies that consider separation mostly restrict it to a fixed one-to-two pattern. ScatterNet~\cite{hu2024multi} is a representative exploration of spaceborne infrared separation tracking. Under a fixed one-to-two setting, it proposes a motion-driven unified Transformer--GAT association model and constructs a two-stage separation-tracking framework to model the trajectory evolution of a parent target separating into two child targets. However, in scenarios such as rocket-stage separation, multi-satellite release, structural disintegration, and debris-cloud evolution, a single parent target may produce a variable number of child targets. Because existing methods do not explicitly model variable-scale ``parent-target--multiple-child-target'' hierarchies, they remain substantially limited in arbitrary One-to-Many scenarios.

\subsection{Joint Detection and Tracking}

With the widespread adoption of end-to-end deep learning frameworks, Joint Detection and Tracking (JDT) has gradually become an important research direction in MOT. Unlike the serial pipeline of TBD, JDT predicts detection boxes and association features within the same network and deeply couples detection and tracking through shared feature representations and joint optimization. This design reduces error accumulation between modules and achieves a better balance between accuracy and efficiency.

Among early single-stage methods, Lu et al.~\cite{lu2020retinatrack} introduced instance-level embeddings into RetinaNet to perform detection and tracking in a single forward pass, balancing identity discrimination and computational efficiency. Wang et al.~\cite{wang2020towards} unified detection and ReID embeddings within a shared feature space to reduce redundant computation and enable real-time MOT. However, detection and ReID do not require exactly the same features, and directly sharing representations can lead to task competition. To address this issue, Liang et al.~\cite{liang2022rethinking} alleviated conflicts between the two tasks through feature decoupling and cross-scale semantic alignment. They also designed a lightweight Re-check Network that uses global identity cues to retrospectively recover missed targets across frames, thereby improving track continuity under occlusion~\cite{liang2022one}. You et al.~\cite{you2023utm} further proposed an identity-aware positive-feedback loop in which identity information constrains detection-feature learning in reverse, enhancing consistency between detection and association.

In recent years, the sequence-modeling and global-relation-modeling capabilities of Transformers have further advanced JDT~\cite{yuan2025tlsh},~\cite{meinhardt2022trackformer},~\cite{zhu2022looking},~\cite{zeng2022motr},~\cite{cai2022memot},~\cite{chu2023transmot}. Attention-based MOT methods generally use queries or global attention mechanisms to jointly model detections and track states, thereby improving long-term association and occlusion recovery. De Plaen et al.~\cite{de2024contrastive} combined DETR with instance-level contrastive learning to make the Transformer more attentive to identity discrimination. For panoramic or large-field-of-view scenes, Luo et al.~\cite{luo2025omnitrack++} introduced dynamic image stabilization and long-term appearance memory mechanisms to alleviate field-of-view distortion, an enlarged search space, and identity ambiguity. Although JDT methods perform well in general visible-light scenarios, their designs remain primarily oriented toward One-to-One data association and do not explicitly model arbitrary One-to-Many target separation.

\begin{figure*}[htbp]
\centering
\includegraphics[width=.98\textwidth]{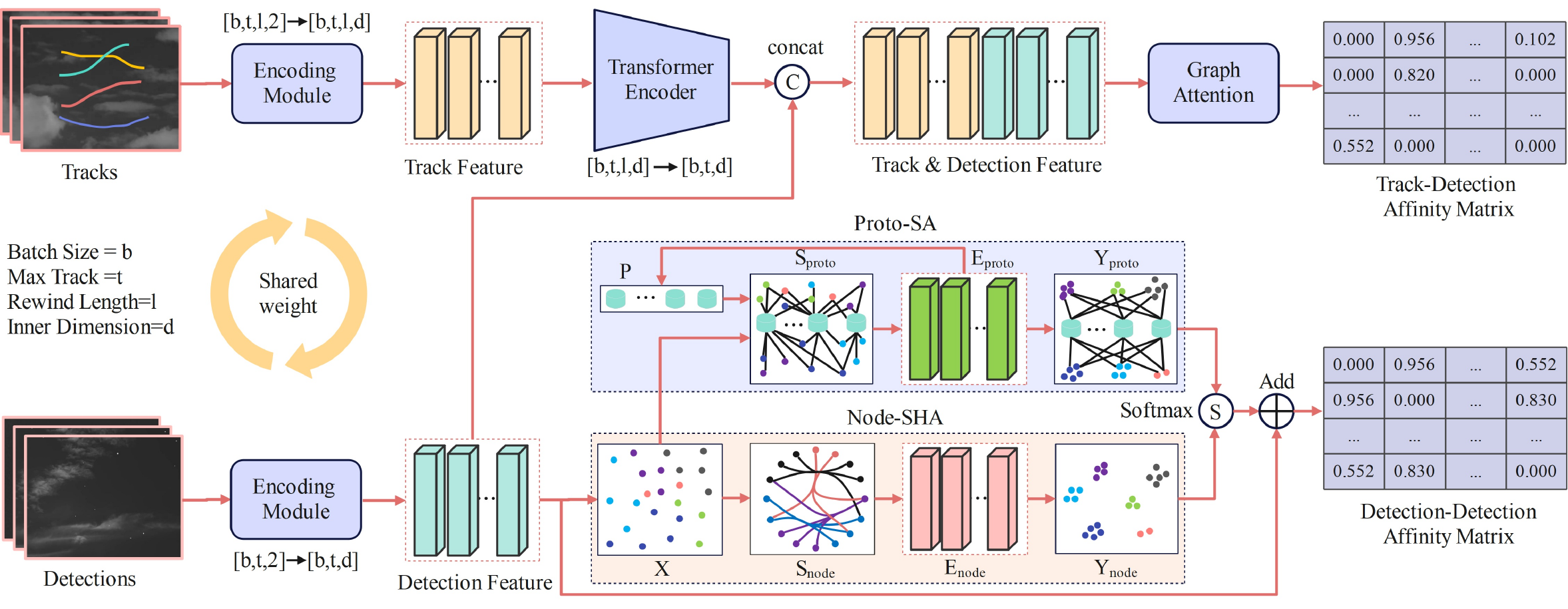}
\caption{Overall architecture of SepTracker. The model first encodes the historical trajectories and current-frame detections, and employs an encoder to aggregate historical motion information. The track--detection association branch generates the track--detection association score matrix through a graph attention network, while the detection--detection relation branch employs Node-SHA and Proto-SA to model local homologous structures and global prototype semantics, respectively, thereby generating the detection--detection homologous affinity matrix. Both matrices are jointly used by DAGIS for candidate-group extraction, main-track consistency verification, and separation-event determination.}
\label{fig:overall}
\end{figure*}

\section{Methodology}

\subsection{Overview}

The overall architecture of SepTracker is shown in Fig.~\ref{fig:overall}. The model inputs consist of historical tracks and detections in the current frame~\cite{zhang2024irprunedet},~\cite{10091167}, where $b$, $t$, $l$, and $d$ denote the batch size, maximum number of tracks, track look-back length, and feature dimension, respectively. The detections are obtained using an infrared small-target detection front end based on frame differencing, threshold segmentation, and connected-component analysis. SepTracker therefore follows the tracking-by-detection paradigm and focuses on track association and separation determination after candidate targets have been obtained. The model outputs two types of relationships: track--detection associations between historical tracks and current detections, and homologous relationships among current detections. To represent track points and detection points uniformly, SepTracker uses a shared encoding module to map two-dimensional coordinates or discrete motion states into $d$-dimensional learnable features. Based on a learnable lookup table~\cite{wang2022learnable}, this module maps discretized coordinates or motion states into learnable vector representations, allowing subsequent networks to express richer motion patterns and potential intention information in a high-dimensional continuous space. A Transformer encoder then aggregates the long-term motion information of each historical track along the temporal dimension. The aggregated track features and current detection features are concatenated along the channel dimension to produce joint track--detection features containing both historical motion and current-location information, which serve as the input to subsequent association inference.

In the track--detection association branch, the joint node features are fed into a Graph Attention Network (GAT)~\cite{dong2022weighted}, which aggregates spatial relationships between track nodes and detection nodes under candidate-adjacency constraints. The cosine similarities between the enhanced features then produce the track--detection matching-score matrix. In the detection--detection relationship branch, the current-frame detection features are fed into D-SHA. Node-SHA constructs node-centered soft hyperedges from Top-$k$ affinity relationships to aggregate local homologous structures within the frame, whereas Proto-SA uses a learnable prototype bank to establish soft associations between detection nodes and global semantic anchors, enhancing representation stability across batches. Pairwise cosine similarities between D-SHA output features produce a detection--detection homologous affinity matrix, which provides the basis for candidate grouping and separation-event confirmation in DAGIS.

During training, we use the binary cross-entropy (BCE) loss, defined as
\begin{equation}
\ell(\hat{y},y)
=
-\left[
y\log\hat{y}
+
(1-y)\log(1-\hat{y})
\right],
\label{eq:bce_loss}
\end{equation}
where $\hat{y}$ denotes the predicted score and $y$ denotes the ground-truth label.

Let $S_{td}\in[0,1]^{L\times N}$ denote the predicted track--detection association score matrix, where $L$ is the number of tracks participating in matching and $N$ is the number of detections in the current frame. During training, the linear assignment cost matrix is constructed as
$D_{td}=\mathbf{1}_{L\times N}-\operatorname{sg}(S_{td})$,
where $\mathbf{1}_{L\times N}$ is an all-ones matrix and $\operatorname{sg}(\cdot)$ denotes the stop-gradient operation.

The LAPJV algorithm is then used to solve the linear assignment problem, and the resulting assignments define a binary selection mask
$B_{td}\in\{0,1\}^{L\times N}$.
Specifically, $B_{td}(i,j)=1$ indicates that the association score between track $i$ and detection $j$ is retained; otherwise, the score is set to zero. Since assignment is a discrete operation, $B_{td}$ is treated as a constant during backpropagation and is used to filter the predicted scores:
$\widetilde{S}_{td}=B_{td}\odot S_{td}$,
where $\odot$ denotes element-wise multiplication and $\widetilde{S}_{td}$ is the filtered track--detection association score matrix. Gradients from this association loss propagate through the retained scores, while the original scores at masked-out positions receive no direct gradient.

Let $T_{td}\in\{0,1\}^{L\times N}$ denote the ground-truth track--detection association matrix. The association loss is defined as:
\begin{equation}
\mathcal{L}_{asso}
=
\frac{1}{LN}
\sum_{i=1}^{L}
\sum_{j=1}^{N}
\ell\!\left(
\widetilde{S}_{td}(i,j),T_{td}(i,j)
\right).
\label{eq:association_loss}
\end{equation}

This loss is averaged over all entries of the valid association matrix, including those set to zero by the mask. For the grouping head, the model predicts a detection--detection homologous probability matrix
$S_{dd}\in[0,1]^{N\times N}$,
with the corresponding ground-truth label matrix
$T_{dd}\in\{0,1\}^{N\times N}$.
Here, $T_{dd}(i,j)=1$ indicates that detections $i$ and $j$ originate from the same main track; otherwise, $T_{dd}(i,j)=0$. No discrete assignment mask is applied to the predicted affinity matrix in the grouping head. Instead, BCE is computed directly between the predicted and ground-truth matrices. The grouping loss is defined as:
\begin{equation}
\mathcal{L}_{group} = \frac{1}{N(N-1)} \sum_{i=1}^{N} \sum_{\substack{j=1 \\ j\ne i}}^{N}
\ell\!\left(S_{dd}(i,j), T_{dd}(i,j)\right),
\label{eq:grouping_loss}
\end{equation}
Finally, the overall training objective is defined as:
\begin{equation}
\mathcal{L}_{total} = \lambda_{asso}\mathcal{L}_{asso} + \lambda_{group}\mathcal{L}_{group},
\label{eq:total_loss}
\end{equation}
where $\lambda_{asso}$ and $\lambda_{group}$ are the weights of the track--detection association loss and detection--detection grouping loss, respectively.

\subsection{Dynamic Adaptive Grouping Inference Strategy}

In arbitrary One-to-Many scenarios, a parent target may produce multiple child targets within a short period, and the number of child targets varies across sequences, including one-to-two, one-to-three, one-to-four, and even one-to-five cases. Conventional One-to-One association allows only one track to match one detection at a time and therefore has difficulty recovering the hierarchical relationship between a main track and multiple homologous child targets.

We therefore propose DAGIS. DAGIS jointly uses the track--detection association matrix and detection--detection homologous affinity matrix output by SepTracker. The former characterizes the matching confidence between tracks and current detections, whereas the latter estimates whether current detections originate from the same main track. DAGIS first extracts candidate groups of homologous detections in the current frame and then verifies whether the detections within each group point to the same main track. A separation event is confirmed when the required conditions are satisfied. This process does not require a predefined separation scale and can adaptively generate candidate child-target groups from the relationships in the current frame.

(1) Construction of the Homologous Affinity Matrix.

Let the tracks in the current frame be $\mathcal{T}=\{t_a\}_{a=1}^{L}$ and the detected targets be $\mathcal{D}=\{o_i\}_{i=1}^{N}$. SepTracker outputs a track--detection association matrix $S_{td}\in[0,1]^{L\times N}$ and a detection--detection homologous affinity matrix $S_{dd}\in[0,1]^{N\times N}$. Here, $S_{td}(a,i)$ denotes the association confidence between track $t_a$ and detection $o_i$, and $S_{dd}(i,j)$ denotes the confidence that detections $o_i$ and $o_j$ belong to homologous targets. Detection--detection homologous probabilities are calculated only for candidate detection pairs that satisfy the spatial-distance constraint. The detection adjacency mask is constructed as:
\begin{equation}
A_{i,j}^{\det} = \mathbf{1}\!\left( \left\|p_i-p_j\right\|_2<\delta_{asso} \right),
\label{eq:detection_adjacency_mask}
\end{equation}
where $p_i$ and $p_j$ denote the positions of detections $o_i$ and $o_j$, respectively, $\delta_{asso}$ is the spatial adjacency threshold, and $\mathbf{1}(\cdot)$ is the indicator function, which equals 1 when the condition is satisfied and 0 otherwise.

Based on the adjacency mask, the detection--detection homologous probability is computed using masked cosine similarity:
\begin{equation}
S_{dd}(i,j)=A_{ij}^{\mathrm{det}}\mathbb{I}(i\neq j)\operatorname{ReLU}\!\left(\cos(\hat{x}_i,\hat{x}_j)\right),
\label{eq:dd_affinity}
\end{equation}
where $\mathbb{I}(i\neq j)$ denotes the indicator function, which equals 1 when the condition is satisfied and 0 otherwise. $\hat{x}_i$ and $\hat{x}_j$ denote the enhanced features of detections $o_i$ and $o_j$, respectively, and $\cos(\cdot,\cdot)$ denotes cosine similarity.

(2) Extraction of Candidate Homologous Detection Pairs.

$S_{dd}$ is the detection--detection homologous relationship matrix, in which $S_{dd}(i,j)$ and $S_{dd}(j,i)$ represent the relationship between the same pair of detections. To avoid repeated computation, only the lower-triangular part of the matrix is retained during inference, and diagonal self-connections are removed as:
\begin{equation}
\overline{S}_{dd}(i,j) = \begin{cases} S_{dd}(i,j), & i>j,\\ 0, & i\leq j. \end{cases}
\label{eq:lower_triangular_affinity}
\end{equation}

Candidate homologous detection pairs are then selected using the grouping threshold:
\begin{equation}
\mathcal{E} = \left\{ (i,j) \mid \overline{S}_{dd}(i,j)>\tau_{group} \right\},
\label{eq:candidate_homologous_pairs}
\end{equation}
where $\mathcal{E}$ denotes the set of candidate homologous detection pairs and $\tau_{group}$ is the grouping threshold.

(3) Connected-Component-Based Candidate Group Generation.

An undirected detection graph $\mathcal{G}_{\det}=(\mathcal{V},\mathcal{E})$ is constructed from the candidate detection-pair set $\mathcal{E}$, where $\mathcal{V}=\{1,2,\ldots,N\}$. If a candidate homologous edge exists between two detections, they are considered likely to originate from the same main track. DAGIS then traverses the undirected graph using breadth-first search (BFS) and extracts all connected components. Each connected component containing at least two detections is regarded as a candidate child-target group, $\mathcal{C}=\{C_g\}_{g=1}^{K}$, where $C_g=\{v_{g,1},\ldots,v_{g,n_g}\}$ and $n_g=|C_g|\geq2$ denotes the number of candidate detections in the $g$th group. The size of each candidate group is determined adaptively from the relationships in the current frame, without prespecifying a fixed one-to-two, one-to-three, or other separation pattern.

(4) Main-Track Consistency Verification.

Relying only on detection--detection homologous scores may produce erroneous groups because spatially adjacent but nonhomologous targets may also exhibit high similarity. To improve grouping reliability, DAGIS further uses the track--detection association matrix to verify main-track consistency for each candidate group.

For each detection, the most likely associated main track is found from the set of confirmed main tracks. A candidate group $C_g$ is accepted as a valid One-to-Many candidate group only when its detections are associated with the same confirmed main track. The matched main track must also have not yet separated or not yet have been confirmed as separated and must remain eligible to participate in separation determination as a main track.

(5) Temporal Confirmation and Adaptive Separation.

To reduce false splitting caused by erroneous grouping in a single frame, child tracks are not generated immediately after a candidate group passes main-track consistency verification. Instead, a temporal confirmation mechanism is introduced. 
DAGIS maintains a separation-hit count for each main track, initialized to $0$. If the current frame contains a candidate group that passes main-track consistency verification and the corresponding main track has been confirmed and remains eligible for separation determination, a valid hit is recorded, the hit count is incremented by $1$, and the count of consecutive frames without a valid hit is reset to $0$. The hit count is retained during $1$ or $2$ consecutive frames without a valid hit. When the number of such frames reaches $3$, the hit count is reset to $0$, and subsequent valid hits are accumulated anew. A One-to-Many separation event is formally confirmed when the accumulated hit count reaches $4$. This mechanism allows brief interruptions and uses evidence from multiple frames to suppress false separation events caused by detection noise or close encounters between non-homologous targets.
After separation is confirmed, the main track is marked inactive, and multiple child tracks are initialized from the detection positions stored in the candidate group. These child tracks share the $main\_id$ of the main track and are distinguished by different $frag\_id$ values.

(6) Supplementary Association for Unconfirmed Groups.

Candidate groups that do not pass main-track consistency verification are not discarded directly. Instead, they are returned to the ordinary track--detection association process to prevent missed associations caused by failed grouping decisions.

In the supplementary association stage, the matching costs for the remaining candidates are recomputed from the track–detection association matrix, and the final associations are obtained using the LAPJV algorithm. Through this step, the model retains conventional One-to-One tracking capability even when homologous grouping scores are unreliable or candidate-group verification fails, thereby improving the robustness of online inference.

\subsection{Dual-space Soft Hyperedge Aggregation}

To enhance the modeling of homologous relationships among detections in arbitrary One-to-Many scenarios, we design D-SHA. Given the detection features in the current frame, this module updates the node representations in two spaces: a local spatial neighborhood and global prototype semantics. Node-SHA constructs local soft hyperedges according to spatial adjacency to capture the local aggregation structure of homologous child targets. Proto-SA establishes soft associations between detection nodes and global semantic anchors through a learnable prototype bank, alleviating representation drift caused by relying solely on local similarity.

Suppose that the current batch contains $N$ valid detections. Their input features are represented as:
$X = \left[ x_1,x_2,\ldots,x_N \right]^{\top} \in \mathbb{R}^{N\times d}$.
A linear mapping is then applied to obtain the hidden representation:
$H = XW_{in}$,
where $W_{in}$ is the learnable input projection matrix.
When $R$ aggregation heads are used, the hidden representation is divided as:
$H = \left[ H^{(1)},H^{(2)},\ldots,H^{(R)} \right]$,
where $H^{(r)}\in\mathbb{R}^{N\times d_h}$.

(1) Node-centered Soft Hyperedge Aggregation.

The node-centered branch models local structural relationships among current detections. For the $r$th aggregation head, the node features are mapped into the node-centered feature space as:
$Z_n^{(r)} = H^{(r)}W_n^{(r)}$.
To avoid establishing invalid associations between spatially distant detection nodes, a candidate adjacency matrix $A^{\det}$ is first constructed from the detection positions. For each center node $h$, its candidate neighborhood is defined as:
\begin{equation}
\mathcal{U}_h = \left\{ i \mid A_{ih}^{\det}=1,\ i\neq h \right\},
\label{eq:candidate_neighborhood}
\end{equation}
Cosine similarities are then calculated within the candidate set, and the $k$ nodes with the highest similarities are selected to form a local soft hyperedge centered at node $h$:
\begin{equation}
\mathcal{N}_h = \operatorname*{ArgTopK}_{i\in\mathcal{U}_h} \left( \cos\!\left(z_i^{(r)},z_h^{(r)}\right),k \right),
\label{eq:topk_neighborhood}
\end{equation}
where $z_i^{(r)}$ denotes the feature of the $i$th detection in the $r$th aggregation head, and $k$ controls the number of neighbors selected when constructing local soft hyperedges, thereby determining the scope of local feature aggregation. Local soft hyperedges enhance detection features by aggregating information from neighboring nodes, and their membership relations are not directly used as the final grouping results of DAGIS. Therefore, $k$ does not directly constrain the size of the final homologous group.

After obtaining the Top-$k$ neighborhood, the module performs column normalization for each soft hyperedge centered at node $h$, yielding the node-centered soft association matrix:
\begin{equation}
S_{node}^{(r)}(i,h) = \frac{ \exp\!\left( \cos\!\left(z_i^{(r)},z_h^{(r)}\right)/\tau_{node} \right) }{ \displaystyle \sum_{j\in\mathcal{N}_h} \exp\!\left( \cos\!\left(z_j^{(r)},z_h^{(r)}\right)/\tau_{node} \right) }, \qquad i\in\mathcal{N}_h,
\label{eq:node_soft_association}
\end{equation}
where $S_{\mathrm{node}}^{(r)}(i,h)$ denotes the aggregation weight for transferring the feature of node $i$ to the soft hyperedge centered at node $h$. The temperature parameter $\tau_{\mathrm{node}}$ controls the sharpness of the neighborhood weight distribution. A smaller $\tau_{\mathrm{node}}$ makes the model focus more strongly on the most similar neighbors, whereas a larger $\tau_{\mathrm{node}}$ produces smoother neighborhood aggregation.

The module then performs two-stage aggregation from nodes to soft hyperedges and from soft hyperedges back to nodes. First, the node features within each soft hyperedge are aggregated into a local soft-hyperedge feature:
\begin{equation}
E_{node}^{(r)} = \left(S_{node}^{(r)}\right)^{\top}Z_n^{(r)},
\label{eq:node_to_hyperedge}
\end{equation}
where $E_{node}^{(r)}$ denotes the local soft-hyperedge features aggregated from the node features.
These local soft-hyperedge features are then propagated back to the corresponding nodes:
\begin{equation}
Y_{node}^{(r)} = S_{node}^{(r)} \left( E_{node}^{(r)}W_e^{(r)} \right),
\label{eq:hyperedge_to_node}
\end{equation}
where $W_e^{(r)}$ is the soft-hyperedge feature transformation matrix and $Y_{node}^{(r)}$ denotes the enhanced detection features output by the node-centered branch. This branch explicitly integrates local structural information from spatially adjacent detections and is therefore suitable for characterizing local detection clusters formed by homologous targets in the current frame.

(2) Prototype-centered Semantic Aggregation.

Reliance solely on local relationships among detections in the current batch is susceptible to detection noise and variations in local density. We therefore further introduce a prototype-centered branch that provides global semantic references for detections through a learnable prototype bank. For the $r$th aggregation head, the learnable prototype bank is defined as:
$P^{(r)} = \left[ p_1^{(r)},p_2^{(r)},\ldots,p_M^{(r)} \right]^{\top} \in\mathbb{R}^{M\times d_h}$,
where, $M$ is the number of prototypes, and  $p_m^{(r)}$ denotes the $m$th learnable prototype. As a set of model parameters, the prototype bank is shared across training batches and updated using gradients during training, providing a shared semantic reference for detection features.
The node features are first mapped into the prototype feature space as:
\begin{equation}
Z_p^{(r)} = H^{(r)}W_p^{(r)},
\label{eq:prototype_projection}
\end{equation}
where $W_p^{(r)}$ is the learnable prototype-space projection matrix.

The cosine similarities between each detection and all prototypes are then calculated, and softmax is used to obtain the initial soft assignment from nodes to prototypes:
\begin{equation}
Q_{proto}^{(r)}(i,m) = \frac{ \exp\!\left( \cos\!\left(z_{p,i}^{(r)},p_m^{(r)}\right)/\tau_{proto} \right) }{ \displaystyle \sum_{u=1}^{M} \exp\!\left( \cos\!\left(z_{p,i}^{(r)},p_u^{(r)}\right)/\tau_{proto} \right) },
\label{eq:node_prototype_assignment}
\end{equation}

The total weight received by each prototype is then normalized along the node dimension to reduce prototype-scale deviations caused by differences in the number of nodes:
\begin{equation}
S_{proto}^{(r)}(i,m) = \frac{ Q_{proto}^{(r)}(i,m) }{ \displaystyle \sum_{\ell=1}^{N}Q_{proto}^{(r)}(\ell,m)+c },
\label{eq:prototype_aggregation_weight}
\end{equation}

The prototype-centered branch likewise employs two-stage aggregation from nodes to prototypes and from prototypes back to nodes. First, $S_{proto}^{(r)}$ is used to aggregate node features into different semantic prototypes:
\begin{equation}
E_{proto}^{(r)} = \left(S_{proto}^{(r)}\right)^{\top}Z_p^{(r)},
\label{eq:node_to_prototype}
\end{equation}
where, $E_{node}^{(r)}$ denotes the prototype-level semantic features, which are obtained through weighted aggregation of node features from the current input and recomputed for each input to enhance the features of the current detection nodes.
The prototype semantic information is then propagated back to the nodes according to the column-normalized node--prototype propagation weights $S_{proto}^{(r)}$:
\begin{equation}
Y_{proto}^{(r)} = S_{proto}^{(r)} \left( E_{proto}^{(r)}W_{pe}^{(r)} \right),
\label{eq:prototype_to_node}
\end{equation}
where $W_{pe}^{(r)}$ is the prototype-semantic feature transformation matrix and $Y_{proto}^{(r)}$ denotes the node features enhanced with prototype-semantic information. The learnable prototypes provide global semantic anchors for the detections, thereby enhancing the consistency of homologous detections in the feature space.

(3) Dual-space Adaptive Fusion.

The node-centered branch focuses more on local spatial structure within the current frame, whereas the prototype-centered branch focuses more on global semantic consistency across batches. Because their relative importance varies across scenes, we use an adaptive gating mechanism to fuse the two branches. For the $i$th node, the fusion weights are predicted from the current node feature as:
\begin{equation}
\left[ \alpha_{node,i}^{(r)}, \alpha_{proto,i}^{(r)} \right] = \operatorname{softmax} \left( W_f^{(r)}h_i^{(r)} \right),
\label{eq:adaptive_fusion_weights}
\end{equation}
where $\alpha_{node,i}^{(r)}$ and $\alpha_{proto,i}^{(r)}$ denote the node-centered and prototype-centered fusion weights, respectively.
The output of the $r$th aggregation head is computed as:
\begin{equation}
Y_i^{(r)} = \alpha_{node,i}^{(r)}Y_{node,i}^{(r)} + \alpha_{proto,i}^{(r)}Y_{proto,i}^{(r)},
\label{eq:head_fusion_output}
\end{equation}
where $Y_i^{(r)}$ denotes the fused feature of node $i$ in the $r$th aggregation head.
After the outputs of all aggregation heads are concatenated, residual connection, LayerNorm, nonlinear activation, and linear projection are used to obtain the enhanced feature $O$. Finally, the model performs residual-style fusion between the detection features produced by dual-space aggregation and the original detection features:
\begin{equation}
X_{\det}^{\prime} = \lambda_{\det}O+\lambda_{org}X,
\label{eq:dsha_residual_fusion}
\end{equation}
where $\lambda_{\det}$ and $\lambda_{org}$ are the fusion coefficients of the dual-space enhanced feature $O$ and the original detection feature $X$, respectively.
The enhanced detection features $X_{\det}^{\prime}$ are used to calculate the detection--detection homologous similarity matrix, thereby assisting subsequent One-to-Many target grouping and track updating.

\section{Experiments}

\subsection{Datasets}

\begin{figure}[htbp]
\centering
\includegraphics[width=.48\textwidth]{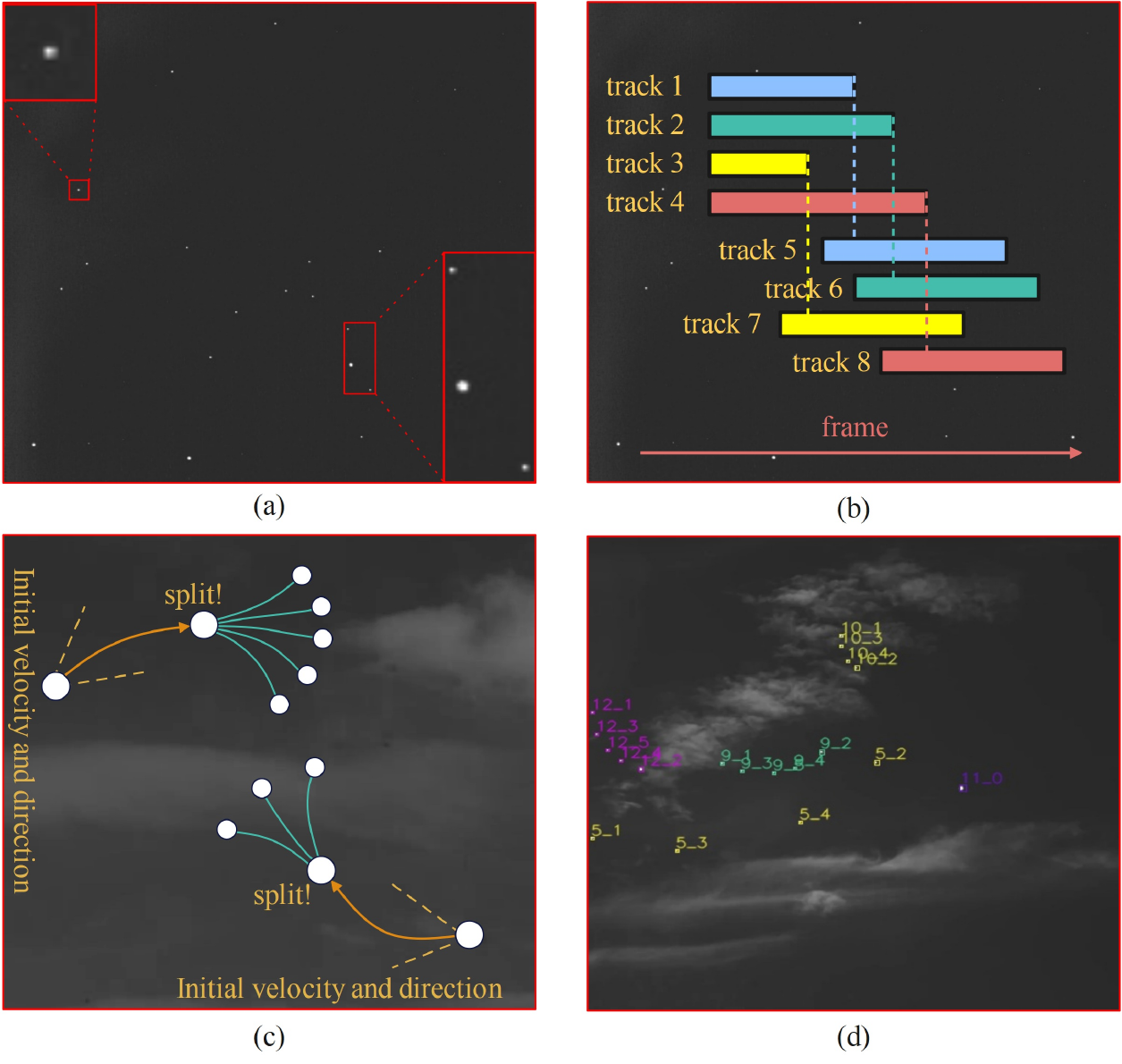}
\caption{Image examples and simulation procedure for the SepTrack datasets. (a) Simulated deep-space background and simulated dim infrared small targets in SepTrackDS, with red boxes and dashed lines indicating the correspondence between the cropped regions in the original image and their magnified views. (b) Generation and arrangement of main tracks in a single video sequence. (c) Simulation of track motion and random One-to-Many separation. (d) Annotated video frame constructed from a real low-altitude infrared background in SepTrackLA.}
\label{fig:dataset}
\end{figure}

To investigate arbitrary One-to-Many separation of infrared small targets during flight, we construct the deep-space infrared dataset SepTrackDS and the low-altitude infrared dataset SepTrackLA. Examples from SepTrackDS are shown in Figs.~\ref{fig:dataset}(a) and~\ref{fig:dataset}(b), and examples from SepTrackLA are shown in Figs.~\ref{fig:dataset}(c) and~\ref{fig:dataset}(d). The dim small targets in both datasets are generated by simulation. Their appearance, brightness distribution, and spatial diffusion characteristics are modeled according to infrared imaging mechanisms, and the target-generation procedure is consistent with that of ScatterNet. It should be emphasized that the targets in both datasets are simulated: SepTrackDS uses simulated deep-space backgrounds, whereas SepTrackLA uses real low-altitude infrared backgrounds.

SepTrackDS is designed for deep-space infrared surveillance and uses simulated deep-space backgrounds containing a dark sky, sparse stars, weak diffuse backgrounds, sensor noise, and a small number of hot pixels to simulate the motion and separation of dim small targets under deep-space conditions. SepTrackLA is designed for low-altitude infrared surveillance and uses real low-altitude infrared backgrounds containing clouds, ground objects, horizons, and complex atmospheric disturbances to evaluate separation tracking in real cluttered backgrounds.

For motion modeling, SepTrackDS and SepTrackLA both use physically reasonable motion models and random separation mechanisms to simulate the trajectory evolution in which a single target produces multiple child targets because of structural disintegration, stage separation, collision perturbation, or debris diffusion. Each separation produces 2--5 child targets. Together, the two datasets constitute a cross-background evaluation benchmark for arbitrary One-to-Many separation tracking of infrared small targets.

\noindent\textbf{Dataset generation strategy.}

SepTrackLA and SepTrackDS each contain 20 infrared video sequences, of which sequences 1--10 are used for training and sequences 11--20 for testing. The main experiments train and test on SepTrackLA according to this split. For cross-background generalization, the model is trained only on the SepTrackLA training set and evaluated directly on the SepTrackDS test set without retraining or fine-tuning. Each video contains 24 source tracks. Four tracks are initialized in the first frame, and new tracks are initialized sequentially before the existing tracks disappear until 24 tracks have been generated, as shown in Fig.~\ref{fig:dataset}(b). The position, velocity, and motion direction of every track are initialized randomly, with brightness jitter and slight directional perturbations added to increase the diversity of motion and observation conditions.

To simulate target separation, one separation event is assigned to each source track at a different time step. Each source track separates into 2--5 child targets at a random time, as shown in Figs.~\ref{fig:dataset}(c) and~\ref{fig:dataset}(d). At the beginning of separation, the child targets inherit the velocity and motion direction of the parent target, with random perturbations added. The homologous child targets therefore initially maintain a degree of motion consistency and subsequently diverge gradually in space, forming a ``main-track--multiple-child-track'' hierarchy and diverse motion patterns.

\noindent\textbf{Annotation format and hierarchical structure.}

Every track in the datasets uses the following hierarchical annotation format:
$label = [frame\_id, main\_id, frag\_id, x, y, w, h, brightness]$,
where $frame\_id$ denotes the frame index, $main\_id$ denotes the main-track identifier, $frag\_id$ denotes the child-track identifier, $x$, $y$, $w$, and $h$ denote the target-center coordinates, width, and height, respectively, and brightness denotes the target pixel brightness. A $frag\_id$ of 0 indicates that the target has not yet separated, whereas a $frag\_id$ greater than 0 identifies a child track generated from a main track. The combination of $main\_id$ and $frag\_id$ characterizes the hierarchy between each main track and its homologous child tracks and supports evaluation over the complete separation process.

\subsection{Evaluation Metrics}

To evaluate both conventional tracking quality and the recovery of separation relationships, we employ the commonly used MOT metrics MOTA and MTS together with two specialized metrics designed for separation behavior: SDA and the proposed SDPA. The central contribution of this work is to enable the model to determine accurately the occurrence and scale of a separation event when a track separates into an arbitrary number of child targets. Accordingly, SDA and SDPA are the primary evaluation metrics in this study and measure the model's ability to recover homologous relationships and separation scales.

\begin{figure}[htbp]
\centering
\includegraphics[width=.48\textwidth]{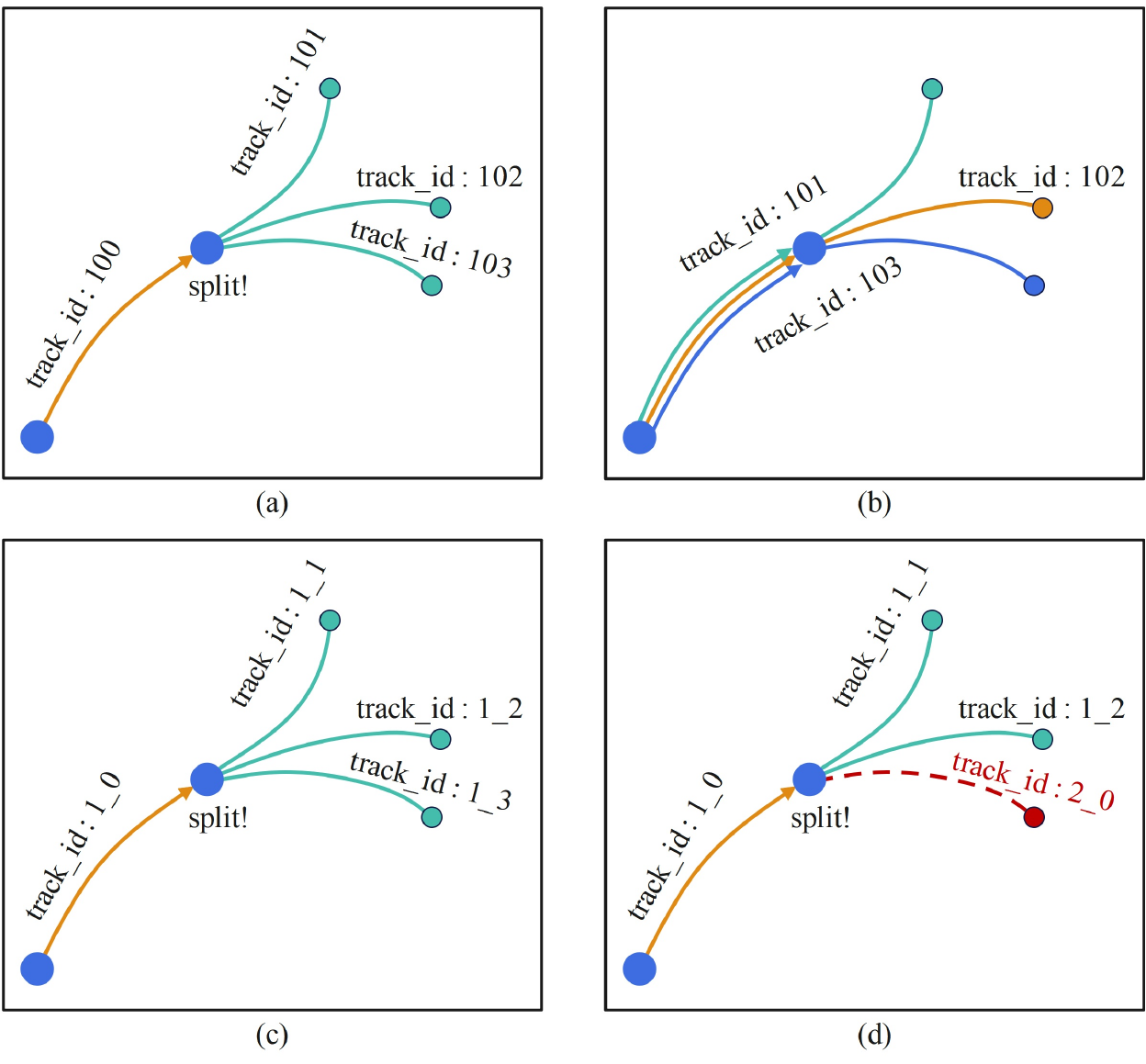}
\caption{Track transformations and determination procedures corresponding to the evaluation metrics. (a) The main track and each child track are treated as independent tracks for MOTA evaluation. (b) The main track is duplicated according to the number of child tracks and concatenated with the corresponding child tracks for MTS evaluation. (c) The main track and all child tracks have the same $main\_id$; both SDA and SDPA regard the separation as completely successful. (d) Only some child tracks have the correct $main\_id$; SDA regards the separation as a failure, whereas SDPA assigns a score of $2/3$.}
\label{fig:eval_met}
\end{figure}

\noindent\textbf{MOTA}. 
The main track before separation and the child tracks after separation are treated as independent tracks, primarily to evaluate the model's basic multi-object tracking capability. During evaluation, different tracks are distinguished using the following combined identifier:
$comb\_id = 100 \times main\_id + frag\_id$,
where $comb\_id$ is the independent track identifier used for MOTA evaluation, and $main\_id$ and $frag\_id$ denote the main-track and child-track identifiers, respectively.
As shown in Fig.~\ref{fig:eval_met}(a), when the main track with $main\_id=1$ separates into three child tracks, the combined identifier of the main track is 100, and those of the three child tracks are 101, 102, and 103. Thus, this separation process corresponds to four mutually independent track identities in the MOTA evaluation.

\noindent\textbf{MTS}.
MTS evaluates the long-term tracking integrity of the main and child tracks before and after separation. Specifically, the history of the main track before separation is first duplicated according to the ground-truth number of child tracks. Each copy of the main track is then concatenated with the corresponding child track to construct a complete track sequence extending from the pre-separation main track to each post-separation child track. As shown in Fig.~\ref{fig:eval_met}(b), when a main track separates into three child tracks, its pre-separation trajectory is duplicated three times and concatenated with the three child tracks, yielding three complete track sequences with identifiers 101, 102, and 103. This metric jointly reflects track continuity before and after separation and recovery of the inheritance relationship between the main and child tracks.

\noindent\textbf{SDA}.
 SDA measures whether all child tracks in a separation event are recovered to the correct main track. It uses a strict matching criterion: a separation event is counted as successful if and only if all its child tracks are matched to the correct main track; otherwise, it is counted as a failure. SDA is defined as:
 $\mathrm{SDA}=N_{\mathrm{success}}/N_{\mathrm{split}}$,
where $N_{success}$ denotes the number of separation events for which all child tracks are correctly recovered and $N_{split}$ denotes the total number of separation events. As shown in Fig.~\ref{fig:eval_met}(c), separation is considered successful when the main track and all child tracks have the same $main\_id$ (all $main\_id$ values are 1). In Fig.~\ref{fig:eval_met}(d), the $main\_id$ of the main track and two child tracks is 1, whereas that of the third child track is 2; the separation is therefore considered a failure. SDA is suitable for evaluating complete separation recognition under strict hierarchical relationships.

\noindent\textbf{SDPA}. 
The strict ``all correct or failure'' criterion of SDA cannot reflect cases in which only some child tracks in a separation event are recovered correctly. We therefore propose SDPA to measure the proportion of child tracks recovered correctly in each separation event. For the $k$th separation event, let $n_k^{gt}$ denote the total number of ground-truth child tracks and $n_k^{correct}$ denote the number of child tracks that are matched One-to-One with the ground-truth child tracks and correctly inherit the main-track identity. The child-track recovery ratio for this event is:
$q_k=n_k^{\mathrm{correct}}/n_k^{\mathrm{gt}}$,
where $q_k$ denotes the child-track recovery ratio of the $k$th separation event, $n_k^{correct}$ is the number of correctly recovered child tracks, and $n_k^{gt}$ is the total number of ground-truth child tracks in that event.

SDPA is then defined as:
\begin{equation}
\mathrm{SDPA} = \frac{1}{N_{split}} \sum_{k=1}^{N_{split}}q_k,
\label{eq:sdpa}
\end{equation}
where $N_{split}$ denotes the total number of separation events and $q_k$ is the child-track recovery ratio of the $k$th event.
For example, in Fig.~\ref{fig:eval_met}(d), if three ground-truth child tracks exist and the system successfully matches two of them, the success ratio for this separation is $2/3$. Unlike SDA, which distinguishes only complete success from failure, SDPA further quantifies the degree of partial recovery and thus evaluates child-track recovery and hierarchical-relation modeling in arbitrary One-to-Many scenarios at a finer granularity.

\subsection{Experimental Results}

All experiments are conducted on a single NVIDIA RTX 4090 GPU. The model is trained for 150 epochs using the Adam optimizer, an initial learning rate of 0.003, and a batch size of 8.

To verify the effectiveness of SepTracker in arbitrary One-to-Many scenarios, we first compare it with ScatterNet, which is capable of handling separation, to evaluate separation determination and tracking performance. We then compare its MOTA with those of DeepSORT~\cite{wojke2017simple}, Deep-OC-SORT~\cite{maggiolino2023deep}, STDFormer~\cite{hu2023stdformer}, BoostTrack~\cite{stanojevic2024boosttrack}, and MOTIP~\cite{gao2025multiple}. Because these conventional MOT methods do not output the hierarchical relationships between main tracks and multiple child tracks, MTS, SDA, and SDPA are not reported for them.

Table~\ref{tab:main_results} presents the main in-domain and cross-background generalization results. Under the in-domain SepTrack\_LA setting, SepTracker achieves MOTA, MTS, SDA, and SDPA values of 94.3\%, 73.0\%, 60.0\%, and 63.9\%, respectively. Compared with ScatterNet, SDA and SDPA improve by 46.2 and 49.8 percentage points, respectively. This improvement occurs mainly because ScatterNet is designed only for a fixed one-to-two pattern and has difficulty adjusting its grouping logic as the separation scale changes. By contrast, SepTracker uses DAGIS to decode variable-scale child-target groups from the homologous affinity matrix, enabling the model to handle complex one-to-three, one-to-four, and one-to-five separation events adaptively.

For trajectory tracking, SepTracker improves MOTA and MTS over ScatterNet by 14.6 and 25.1 percentage points, respectively. MOTA evaluates the main track and each child track as independent identities and primarily reflects basic track--detection association capability. MTS additionally evaluates the quality of the complete tracks formed by concatenating each main track with its homologous child tracks and is therefore more sensitive to separation determination and hierarchical-relation recovery. Consequently, the improvement in MTS is larger after DAGIS and D-SHA are introduced.

Under the cross-background setting, the model is trained only on SepTrackLA and tested directly on SepTrackDS. Under LA$\rightarrow$DS, SepTracker achieves MOTA, MTS, SDA, and SDPA values of 94.2\%, 72.6\%, 59.6\%, and 63.3\%, respectively, which are only 0.1, 0.4, 0.4, and 0.6 percentage points lower than the corresponding LA$\rightarrow$LA in-domain results. These results indicate that the track-association and homologous-relation features learned by the model generalize well.

\begin{table*}[t]
\centering
\caption{Comparison with existing methods on the SepTrack dataset. Best results are highlighted in bold.}
\vspace{3pt} 
\begin{tabular}{lcccc}
\toprule
Method & MOTA (\%) & MTS (\%) & SDA (\%) & SDPA (\%) \\
\midrule
DeepSORT~\cite{wojke2017simple} & 94.1 & -- & -- & -- \\
Deep-OC-SORT~\cite{maggiolino2023deep} & 93.8 & -- & -- & -- \\
STDFormer~\cite{hu2023stdformer} & 84.1 & -- & -- & -- \\
BoostTrack~\cite{stanojevic2024boosttrack} & 93.5 & -- & -- & -- \\
MOTIP~\cite{gao2025multiple} & \textbf{95.7} & -- & -- & -- \\
ScatterNet~\cite{hu2024multi} & 79.7 & 47.9 & 13.8 & 14.1 \\
SepTracker (LA,Our) & 94.3 & \textbf{73.0} & \textbf{60.0} & \textbf{63.9} \\
SepTracker (DS,Our) & 94.2 & 72.6 & 59.6 & 63.3 \\
\bottomrule
\end{tabular}
\label{tab:main_results}
\end{table*}

To further analyze the model's adaptability to different separation scales, we conduct fine-grained statistics for One-to-Many scenarios and separately evaluate separation-tracking performance under One-to-Two, One-to-Three, One-to-Four, and One-to-Five settings. The results are shown in Table~\ref{tab:separation_scales}. MOTA remains high across different separation scales, indicating that variations in the number of child targets have little effect on basic track--detection association. This is because MOTA primarily evaluates the main and child tracks as independent targets and focuses on overall tracking accuracy rather than the model's separation capability. By contrast, MTS generally decreases as the number of child targets increases from 2 to 5 because the model must simultaneously maintain hierarchical consistency between the main track and a larger number of child tracks, making complete recovery of the separation event increasingly difficult.

Furthermore, SDA and SDPA are lower for one-to-two separation than for one-to-three separation. Although the one-to-two structure is simpler, it contains fewer intra-group detection pairs for determining homologous relationships and therefore provides relatively limited consistency evidence. From one-to-three to one-to-five separation, SDA and SDPA decrease overall, indicating that increasing the number of homologous child targets raises the probability of local proximity interference, missed associations, and misclassification of group members, thereby increasing the difficulty of complete grouping and main-track inheritance.

\begin{table}[t]
\centering
\caption{Fine-grained evaluation results of SepTracker under different One-to-Many separation scales.}
\vspace{3pt}
\begin{tabular}{ccccc}
\toprule
Separation Type & MOTA (\%) & MTS (\%) & SDA (\%) & SDPA (\%) \\
\midrule
One-to-Two & 94.7 & 97.5 & 61.0 & 62.7 \\
One-to-Three & 95.4 & 83.6 & 72.1 & 73.2 \\
One-to-Four & 94.3 & 68.8 & 58.3 & 65.8 \\
One-to-Five & 93.3 & 60.0 & 49.2 & 54.6 \\
One-to-Many & 94.3 & 73.0 & 60.0 & 63.9 \\
\bottomrule
\end{tabular}
\label{tab:separation_scales}
\end{table}

Table~\ref{tab:time_ranges} reports the cumulative results from the first frame to different ending frames. As the cumulative interval extends from 200 to 1000 frames, MOTA varies only slightly, indicating that the model maintains stable overall tracking accuracy over long sequences. The cumulative numbers of identity switches (IDs), false positives (FP), and false negatives (FN) increase with the evaluated frame range, mainly because the statistical interval becomes longer rather than because the tracking quality continuously deteriorates in later frames.

\begin{table}[t]
\centering
\caption{SepTracker tracking performance over different temporal ranges.}
\vspace{3pt}
\begin{tabular}{ccccc}
\toprule
Frame Range & MOTA (\%) & IDs & FP & FN \\
\midrule
1--200 & 92.8 & 49 & 34 & 1540 \\
1--400 & 93.5 & 111 & 81 & 2916 \\
1--600 & 93.7 & 170 & 152 & 4341 \\
1--800 & 93.8 & 223 & 233 & 5674 \\
1--1000 & 94.3 & 238 & 235 & 6025 \\
\bottomrule
\end{tabular}
\label{tab:time_ranges}
\end{table}


\subsection{Ablation Studies}

To verify the effectiveness of each component, we use ScatterNet as the baseline model and progressively introduce DAGIS, Node-SHA, Proto-SA, and the complete D-SHA while keeping the backbone structure, training configuration, and dataset split unchanged. Ablation experiments are conducted on SepTrack\_LA, and the results are presented in Table~\ref{tab:ablation}.

Without any newly introduced module, the ScatterNet baseline achieves SDA and SDPA values of only 13.8\% and 14.1\%, respectively. This is because ScatterNet is designed for a fixed one-to-two pattern and has difficulty handling arbitrary One-to-Many events with an unknown and variable number of child targets, resulting in clear deficiencies in homologous grouping and separation-scale determination.

After DAGIS is introduced, SDA and SDPA increase to 55.8\% and 60.1\%, respectively, representing improvements of 42.0 and 46.0 percentage points over the baseline; MTS also increases from 47.9\% to 71.5\%. These results show that DAGIS can adaptively decode multiple child targets originating from the same source track from the detection--detection homologous affinity matrix, giving the model variable-scale separation-recognition capability and improving continuous association between the main track and its homologous child tracks.

When Node-SHA is added on top of DAGIS, SDA and SDPA reach 58.3\% and 62.2\%, respectively. Node-SHA constructs node-centered soft hyperedges through candidate adjacency and Top-$k$ affinity relationships and aggregates the local structural information of homologous child targets within the current frame, thereby strengthening local grouping discrimination.

When Proto-SA is added on top of DAGIS, SDA and SDPA reach 57.5\% and 61.9\%, respectively. Proto-SA uses learnable prototypes to establish cross-batch semantic anchors, providing more stable global references for detection features with similar homologous patterns and thereby improving homologous-relation modeling under complex backgrounds and target-appearance variations.

When Node-SHA and Proto-SA are both introduced to form the complete D-SHA, MOTA, MTS, SDA, and SDPA reach 94.3\%, 73.0\%, 60.0\%, and 63.9\%, respectively. Compared with DAGIS alone, SDA and SDPA further improve by 4.2 and 3.8 percentage points. These results demonstrate the complementarity between the local structural aggregation of Node-SHA and the global semantic constraints of Proto-SA. Their fusion produces more reliable detection--detection homologous affinities.

In terms of efficiency, the complete model increases the number of parameters from 2.47M to only 2.55M, an increase of 0.08M. Although the frame rate decreases from 79.0 to 72.5 FPS, the model retains real-time processing capability. The proposed modules therefore deliver substantial performance gains without introducing a significant computational burden, demonstrating favorable efficiency and practicality.

\begin{table*}[t]
\centering
\caption{Ablation comparison of DAGIS, Node-SHA, Proto-SA, and D-SHA. The best results are shown in bold.}
\vspace{3pt}
\scriptsize
\renewcommand{\arraystretch}{1.15}
\setlength{\tabcolsep}{3pt}
\begin{tabular}{c cc cccccc}
\toprule
\multirow{2}{*}{DAGIS} & \multicolumn{2}{c}{D-SHA} & \multirow{2}{*}{MOTA(\%) $\uparrow$} & \multirow{2}{*}{MTS(\%) $\uparrow$} & \multirow{2}{*}{SDA(\%) $\uparrow$} & \multirow{2}{*}{SDPA(\%) $\uparrow$} & \multirow{2}{*}{Params (M)} & \multirow{2}{*}{FPS} \\
\cmidrule(lr){2-3}
 & Node-SHA & Proto-SA & & & & & & \\
\midrule
 & & & 79.7 & 47.9 & 13.8 & 14.1 & \textbf{2.47} & \textbf{79.0} \\
$\checkmark$ & & & 94.2 & 71.5 & 55.8 & 60.1 & 2.47 & 79.0 \\
$\checkmark$ & $\checkmark$ & & 94.3 & 71.2 & 58.3 & 62.2 & 2.51 & 76.2 \\
$\checkmark$ & & $\checkmark$ & 94.3 & 71.8 & 57.5 & 61.9 & 2.52 & 75.7 \\
$\checkmark$ & $\checkmark$ & $\checkmark$ & \textbf{94.3} & \textbf{73.0} & \textbf{60.0} & \textbf{63.9} & 2.55 & 72.5 \\
\bottomrule
\end{tabular}
\label{tab:ablation}
\end{table*}

\subsection{DAGIS Threshold Sensitivity Analysis}
To analyze the effect of $\tau_{group}$ on homologous grouping by DAGIS, we conduct a threshold-sensitivity experiment, as shown in Table~\ref{tab:tau_group}. When $\tau_{group}=0.0$, the model achieves its best performance, with MOTA, MTS, SDA, and SDPA values of 94.3\%, 73.0\%, 60.0\%, and 63.9\%, respectively. This is because the homologous affinity matrix is already constrained by candidate adjacency, and a low threshold preserves weak but valid homologous connections among dim small targets. As $\tau_{group}$ increases, SDA, SDPA, and MTS decrease overall. When the threshold reaches 0.4, these three metrics decline to 48.3\%, 56.2\%, and 68.3\%, respectively, indicating that an excessively high threshold filters out weak connections between truly homologous targets and causes incomplete grouping. In contrast, MOTA changes only slightly, showing that this threshold mainly affects separation determination and homologous-relation recovery.

\begin{table}[t]
\centering
\caption{Comparison of different $\tau_{group}$.Best results are highlighted in bold.}
\vspace{3pt}
\begin{tabular}{ccccc}
\toprule
$\tau_{group}$ & MOTA (\%) & MTS (\%) & SDA (\%) & SDPA (\%) \\
\midrule
\textbf{0.0} & \textbf{94.3} & \textbf{73.0} & \textbf{60.0} & \textbf{63.9} \\
0.1 & 94.3 & 71.1 & 58.8 & 63.6 \\
0.2 & 93.9 & 71.9 & 57.1 & 61.7 \\
0.3 & 93.6 & 71.6 & 55.4 & 61.7 \\
0.4 & 92.1 & 68.3 & 48.3 & 56.2 \\
\bottomrule
\end{tabular}
\label{tab:tau_group}
\end{table}

\begin{figure*}[htbp]
\centering
\includegraphics[width=.90\textwidth]{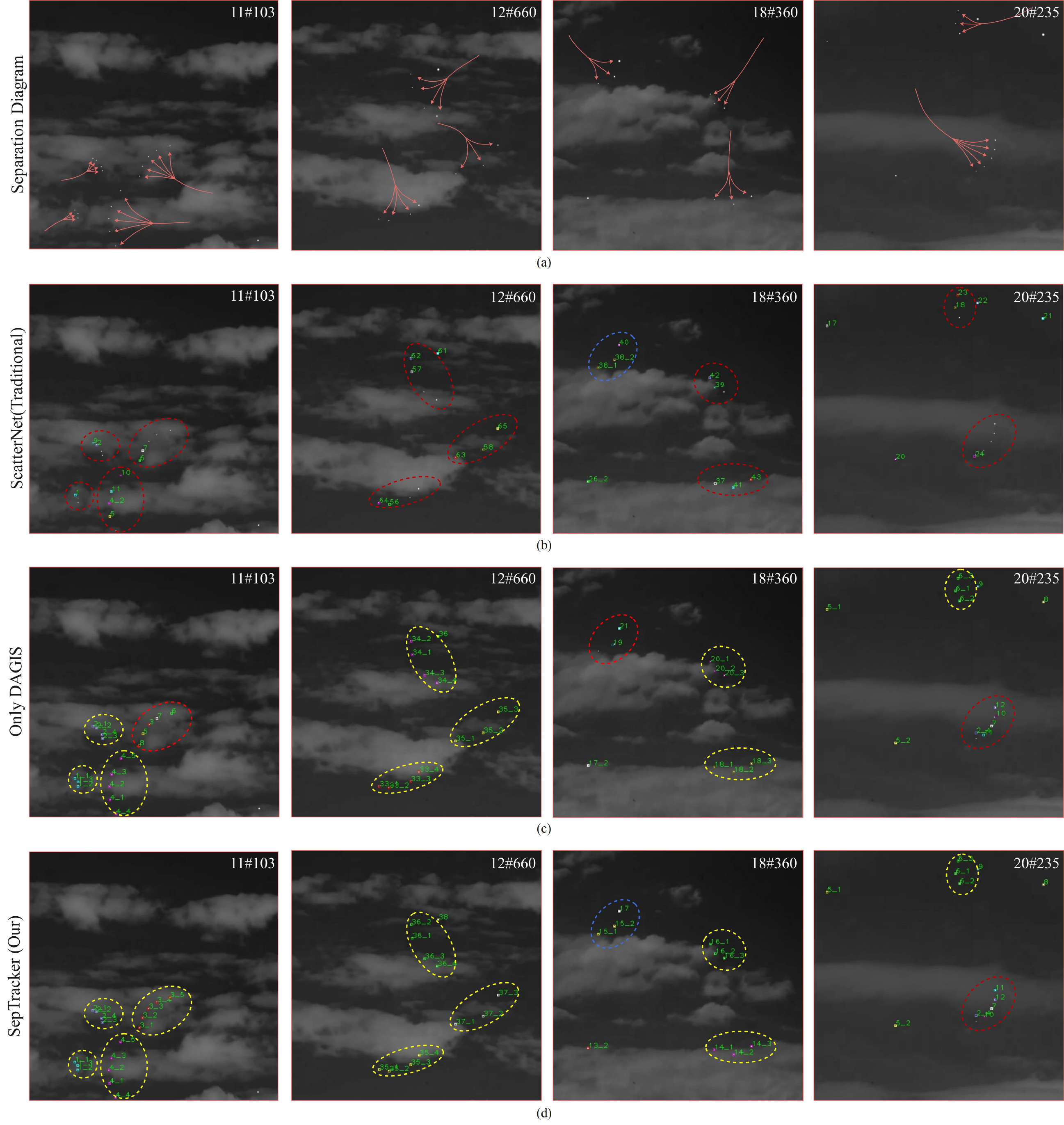}
\caption{Qualitative comparison of ScatterNet, the variant using only DAGIS, and the proposed SepTracker at key frames (\#103, \#660, \#360, and \#235) of videos 11, 12, 18, and 20. Red, blue, and yellow dashed circles indicate separation failure, partial separation success, and separation success, respectively. (a) Schematic representation of track separation at the corresponding key frames. (b) Visualization results of the ScatterNet baseline. (c) Visualization results obtained using only DAGIS. (d) Visualization results of the complete SepTracker (DAGIS + D-SHA).}
\label{fig:visual}
\end{figure*}

\begin{figure}[htbp]
\centering
\includegraphics[width=.48\textwidth]{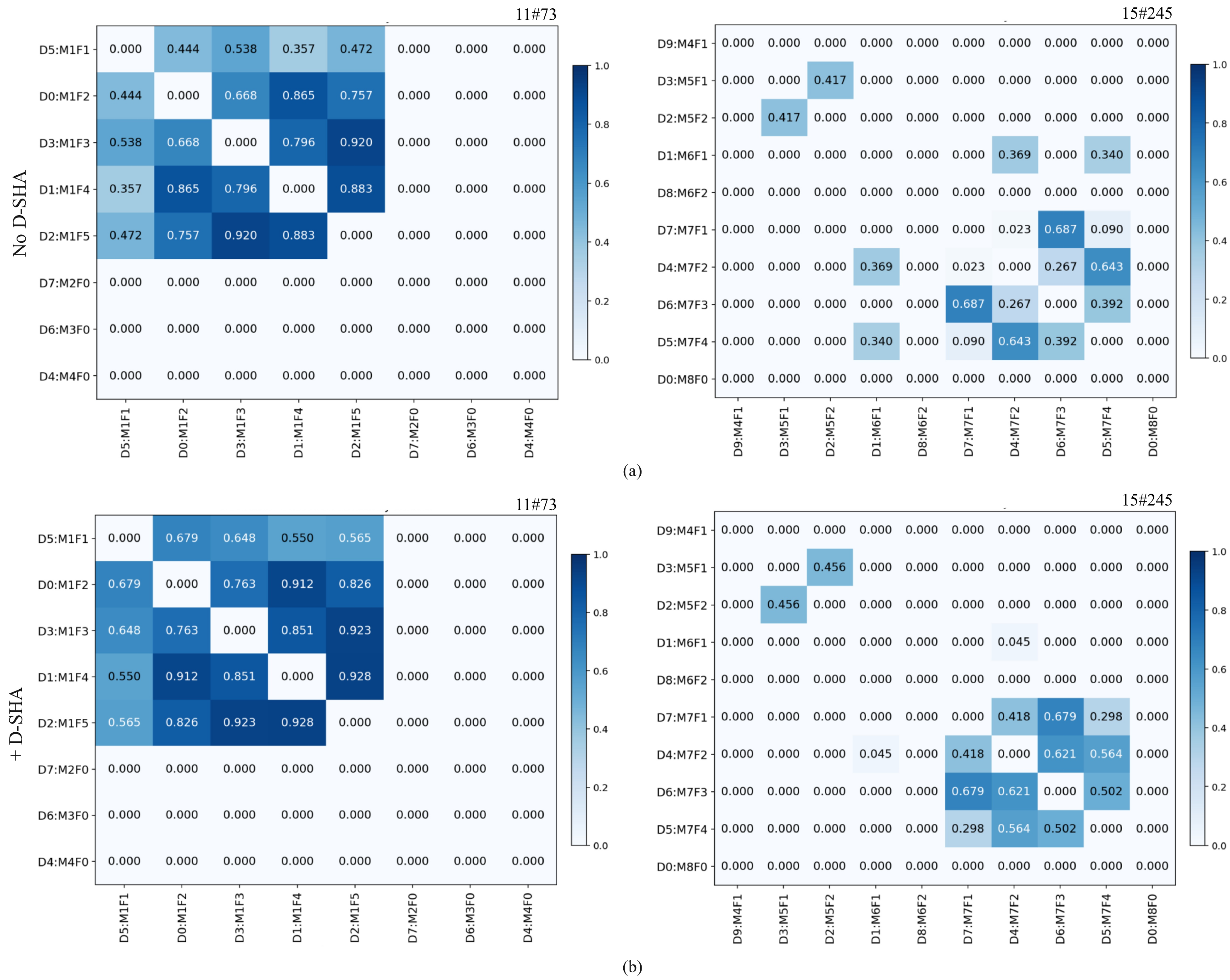}
  \caption{Comparison of detection--detection homologous affinity matrices before and after D-SHA. Key frames (\#73 and \#245) from videos 11 and 15 are shown. (a) Without D-SHA. (b) With D-SHA. Both axes denote detections in the current frame. In the label format D-M-F, D, M, and F denote the detection identifier, main-track identifier, and child-track identifier, respectively. Each matrix element represents the affinity that two detections originate from the same source track.}
\label{fig:vis_matrix}
\end{figure}

\begin{figure}[htbp]
\centering
\includegraphics[width=.48\textwidth]{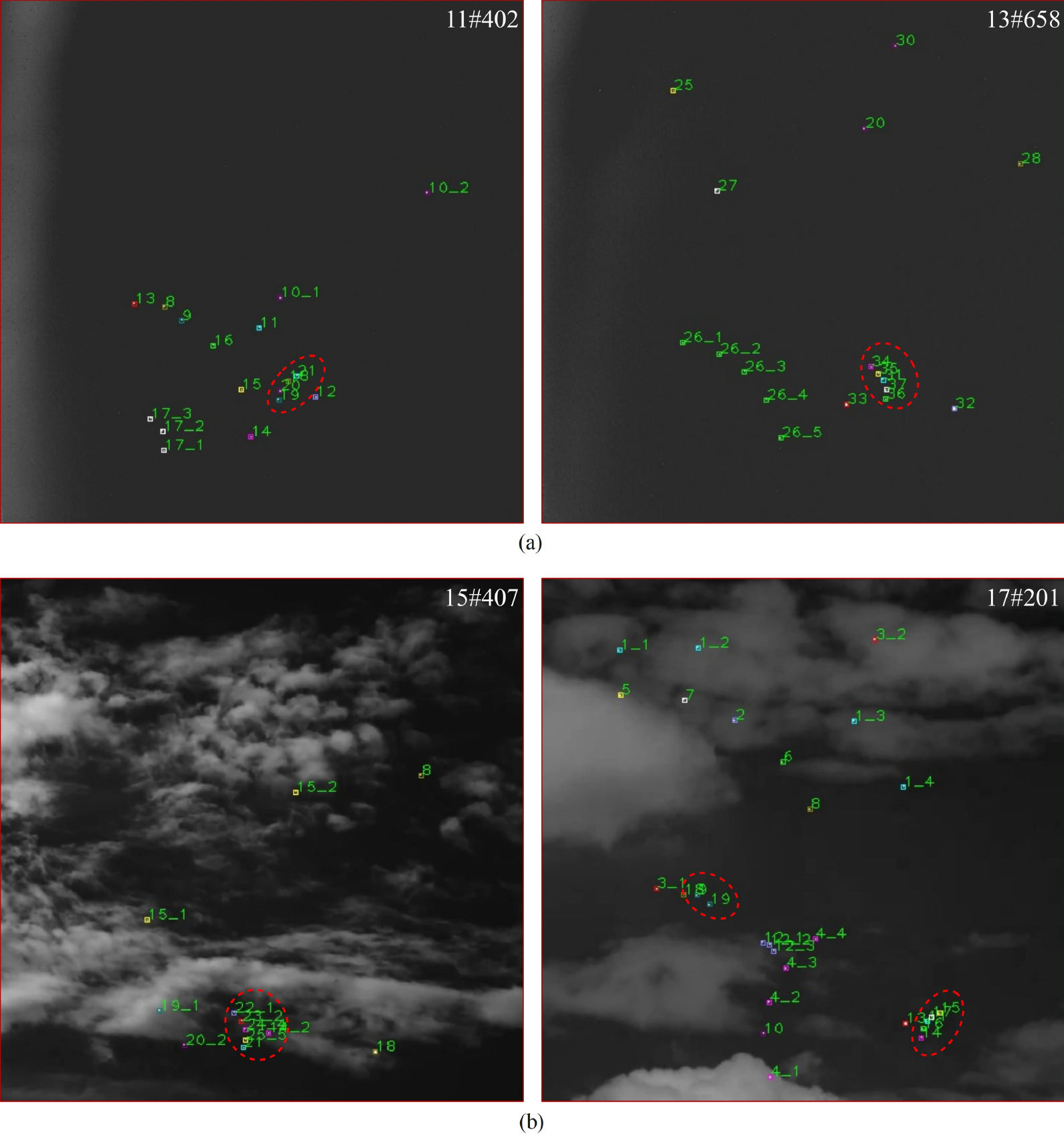}
\caption{Representative failure cases of separation determination by SepTracker on the SepTrackDS and SepTrackLA test sets. (a) Frame 402 of video 11 and frame 658 of video 13 from SepTrackDS. (b) Frame 407 of video 15 and frame 201 of video 17 from SepTrackLA. Red dashed circles indicate regions where the separation relationships are not fully recovered.}
\label{fig:vis_fail}
\end{figure}

\subsection{D-SHA Analysis}

To analyze the effects of the key D-SHA hyperparameters on arbitrary One-to-Many separation tracking, we evaluate the number of prototypes $M$, prototype-centered temperature $\tau_{proto}$, node-centered temperature $\tau_{node}$, node-centered Top-$k$, and number of aggregation heads $R$, while keeping the backbone network, data-processing pipeline, training strategy, and random seed unchanged.

\noindent\textbf{Effect of the Number of Prototypes $M$}. 
Proto-SA aligns and aggregates cross-batch semantics through learnable prototypes. Consequently, the number of prototypes $M$ determines both the partition granularity and representation capacity of the global semantic space. As shown in Table~\ref{tab:proto_num}, SDA and SDPA improve continuously as $M$ increases from 14 to 16, indicating that a moderate increase in the number of prototypes helps form more fine-grained semantic anchors. Performance decreases when $M>16$ because an excessively large $M$ leaves some prototypes with insufficient valid samples and increases semantic overlap among prototypes, resulting in unstable updates of the semantic centers. The best overall performance is obtained at $M=16$.

\begin{table}[t]
\centering
\caption{Comparison of different prototype numbers $M$.Best results are highlighted in bold.}
\vspace{3pt}
\begin{tabular}{ccccc}
\toprule
$M$ & MOTA(\%) & MTS(\%) & SDA(\%)  & SDPA(\%) \\
\midrule
14 & 94.0 & 70.5 & 52.5 & 57.0 \\
15 & 94.3 & 71.7& 57.9 & 61.5 \\
\textbf{16} & \textbf{94.3} & \textbf{73.0} & \textbf{60.0} & \textbf{63.9} \\
17 & 94.2 & 72.1 & 55.2 & 59.0 \\
18 & 94.2 & 70.8 & 55.0 & 58.8 \\
\bottomrule
\end{tabular}
\label{tab:proto_num}
\end{table}

\noindent\textbf{Effect of the prototype-centric temperature $\tau_{proto}$}.
The prototype temperature $\tau_{proto}$ controls the smoothness of the soft assignment of detection nodes to different prototypes. A small $\tau_{proto}$ makes nodes concentrate excessively on a few prototypes and limits coverage of diverse homologous patterns, whereas a large $\tau_{proto}$ makes the assignment overly uniform and weakens discrimination among semantic centers. Table~\ref{tab::tau_proto} shows that MTS, SDA, and SDPA achieve their best results when $\tau_{proto}=0.7$, indicating that this setting provides a favorable balance between intra-prototype compactness and inter-prototype discrimination.

\begin{table}[t]
\centering
\caption{Comparison of different prototype temperatures $\tau_{proto}$. The best results are shown in bold.}
\vspace{3pt}
\begin{tabular}{ccccc}
\toprule
$\tau_{proto}$ & MOTA(\%) & MTS(\%) & SDA(\%)  & SDPA(\%) \\
\midrule
0.4 & 94.2 & 71.8 & 58.6 & 62.7 \\
0.5 & 94.2 & 72.0 & 58.6 & 62.9 \\
0.6 & 94.3 & 72.1 & 58.8 & 63.1 \\
\textbf{0.7} & \textbf{94.3} & \textbf{73.0} & \textbf{60.0} & \textbf{63.9} \\
0.8 & 94.3 & 72.1 & 58.8 & 63.7 \\
0.9 & 94.3 & 72.1 & 58.7 & 62.9 \\
\bottomrule
\end{tabular}

\label{tab::tau_proto}
\end{table}


\noindent\textbf{Effect of the Node Temperature $\tau_{node}$}. 
The node temperature $\tau_{node}$ controls the sharpness of the neighbor weights within each Node-SHA soft hyperedge. A small $\tau_{node}$ concentrates the weights on very few high-affinity neighbors and may omit other genuinely homologous members, whereas a large $\tau_{node}$ makes the weights excessively smooth and weakens key local structures. As shown in Table~\ref{tab:tau_node}, the best overall performance is achieved at $\tau_{node}=0.7$, indicating that this setting provides a favorable balance between emphasizing high-affinity neighbors and maintaining neighborhood stability.

\begin{table}[t]
\centering
\caption{Comparison of different node temperatures $\tau_{node}$. The best results are shown in bold.}
\vspace{3pt}
\begin{tabular}{ccccc}
\toprule
$\tau_{node}$ & MOTA(\%) & MTS(\%) & SDA(\%)  & SDPA(\%) \\
\midrule
0.4 & 94.3 & 72.9 & 58.8 & 63.5 \\
0.5 & 94.3 & 72.0 & 58.8 & 63.6 \\
0.6 & 94.3 & 72.7 & 59.8 & 63.9 \\
\textbf{0.7} & \textbf{94.3} & \textbf{73.0} & \textbf{60.0} & \textbf{63.9} \\
0.8 & 94.3 & 72.9 & 59.6 & 63.9 \\
0.9 & 94.3 & 72.2 & 57.5 & 62.4 \\
\bottomrule
\end{tabular}
\label{tab:tau_node}
\end{table}

\noindent\textbf{Effect of Top-$k$ in Node-SHA}. 
Top-$k$ in Node-SHA determines the neighborhood size of each node-centered soft hyperedge and directly affects homologous-neighborhood coverage and noise introduction. When $k$ is too small, each hyperedge contains only a few neighbors and may omit genuinely homologous members because of similarity-ranking errors, missed detections, or false detections. When $k$ is too large, more nonhomologous interfering nodes are incorporated into each hyperedge, causing weight dilution and over-smoothing. Table~\ref{tab:topk} shows that $k=8$ achieves the best overall performance and provides a favorable balance between homologous-cluster coverage and noise suppression.

\begin{table}[t]
\centering
\caption{Comparison of different Top-$k$ settings. The best results are shown in bold.}
\vspace{3pt}
\begin{tabular}{ccccc}
\toprule
$k$ & MOTA(\%) & MTS(\%) & SDA(\%)  & SDPA(\%) \\
\midrule
5 & 94.3 & 71.8 & 57.5 & 61.2 \\
6 & 94.3 & 72.8 & 58.3 & 62.4 \\
7 & 94.2 & 72.8 & 59.2 & 63.5 \\
\textbf{8} & \textbf{94.3} & \textbf{73.0} & \textbf{60.0} & \textbf{63.9} \\
9 & 94.3 & 72.7 & 59.2 & 63.3 \\
10 & 94.2 & 72.0 & 57.9 & 61.6 \\
\bottomrule
\end{tabular}

\label{tab:topk}
\end{table}

\noindent\textbf{Effect of the Number of D-SHA Aggregation Heads $R$}. 
The number of aggregation heads $R$ determines how the feature dimension is partitioned. Table~\ref{tab:num_heads} shows that $R=1$ achieves the best performance and that performance decreases as the number of heads increases. This occurs because homologous semantics exhibit strong consistency and a compact distribution. Using too many aggregation heads over-partitions the feature dimension, reducing the representation capacity of each head and increasing optimization difficulty. Single-head aggregation is therefore more suitable for the current data and feature scales.

\begin{table}[t]
\centering
\caption{Comparison of different numbers of aggregation heads $R$. The best results are shown in bold.}
\vspace{3pt}
\begin{tabular}{ccccc}
\toprule
$R$ & MOTA(\%) & MTS(\%) & SDA(\%)  & SDPA(\%) \\
\midrule
\textbf{1} & \textbf{94.3} & \textbf{73.0} & \textbf{60.0} & \textbf{63.9} \\
2 & 94.3 & 71.7 & 56.2 & 60.4 \\
4 & 94.3 & 70.5 & 55.8 & 59.7 \\
8 & 94.2 & 69.8 & 52.5 & 57.1 \\
\bottomrule
\end{tabular}
\label{tab:num_heads}
\end{table}


\subsection{Visualization Analysis}

To compare separation-determination capability in arbitrary One-to-Many scenarios intuitively, we select four videos from the SepTrackLA test set and show the results of ScatterNet, a variant using only DAGIS, and the complete SepTracker (DAGIS + D-SHA) at key frames, as presented in Fig.~\ref{fig:visual}.

As shown in Fig.~\ref{fig:visual}(b), ScatterNet has difficulty recovering complete separation relationships in arbitrary One-to-Many scenarios, mainly because it models only a fixed one-to-two pattern. When the actual scene contains a variable number of child targets, the model has difficulty establishing the relationships between the main track and all homologous child tracks. Figure~\ref{fig:visual}(c) shows that after DAGIS is introduced, the model can extract variable-scale candidate groups from the detection--detection homologous affinity matrix and handle One-to-Many events without prespecifying the separation scale. After D-SHA is further introduced, the local structural aggregation of Node-SHA and the cross-batch semantic constraints of Proto-SA jointly improve the detection representations, making separation determination more stable.

To analyze the effect of D-SHA on homologous-relation modeling, Fig.~\ref{fig:vis_matrix} compares the detection--detection homologous affinity matrices before and after D-SHA is introduced. The rows and columns of each matrix correspond to current-frame detections, and each element represents the affinity that two detections originate from the same source track. Ideally, homologous child targets should maintain high affinity, whereas nonhomologous targets should produce low responses.

In frame 73 of video 11, the homologous affinities among child targets $D5-M1F1$, $D0-M1F2$, $D3-M1F3$, $D1-M1F4$, and $D2-M1F5$ are enhanced overall after D-SHA is introduced, forming a more continuous high-response region. This result indicates that D-SHA improves feature consistency among multiple child targets generated from the same main track.

Frame 245 of video 15 demonstrates the suppression of erroneous associations by D-SHA. Without D-SHA, responses of 0.369 and 0.340 appear between the nonhomologous target $D1-M6F1$ and $D4-M7F2$ and $D5-M7F4$, respectively. After D-SHA is introduced, the corresponding affinities decrease to 0.045 and 0, respectively. At the same time, intra-group affinities are enhanced between the homologous child targets $D3-M5F1$ and $D2-M5F2$, as well as among $D7-M7F1$, $D4-M7F2$, $D6-M7F3$, and $D5-M7F4$. These results show that D-SHA can both improve homologous consistency and suppress erroneous responses between nonhomologous detections.

Fig.~\ref{fig:vis_fail} presents four failure cases of separation determination by SepTracker on the SepTrackDS and SepTrackLA datasets, with the failed regions highlighted by red dashed circles. In these scenarios, multiple child targets cluster within a confined spatial region during the separation process. Small inter-target distances and similar motion states reduce the discriminability of detection–detection homologous affinities, making the detection nodes prone to incorrect grouping and ultimately causing separation determination failures. Future work could incorporate motion-consistency constraints over longer temporal horizons to improve the model’s ability to distinguish densely clustered child targets, thereby further enhancing the robustness of separation determination across different backgrounds and complex scenarios.

In summary, the trajectory outputs, homologous affinity matrices, and representative failure cases provide a three-level analysis of SepTracker in terms of tracking results, relational features, and the applicability limits of the method, respectively. These visualization results not only validate the effectiveness of DAGIS and D-SHA in arbitrary One-to-Many separation scenarios but also reveal the major challenges faced by the model under extremely dense-target conditions.

\section{Conclusion}

For arbitrary One-to-Many separation of dim infrared small targets, we propose the separation-aware multi-object tracking method SepTracker and construct the low-altitude infrared dataset SepTrackLA, the deep-space infrared dataset SepTrackDS, and the separation-evaluation metric SDPA, providing benchmarks for training, in-domain testing, and cross-background generalization evaluation for this task. SepTracker uses DAGIS to decode variable-scale groups of homologous child targets from a learned homologous affinity matrix and employs D-SHA to jointly enhance local aggregation structure in the current frame and global semantic consistency across batches, thereby improving separation determination and track association. Experimental results demonstrate that SepTracker achieves favorable performance in MOTA, MTS, SDA, and SDPA. Ablation experiments, threshold-sensitivity analysis, D-SHA hyperparameter analysis, and visualization results further validate the role of each component. The LA$\rightarrow$DS evaluation also demonstrates a degree of cross-background generalization. Future work will collect and annotate real infrared sequences involving One-to-Many separation and investigate robust tracking under more complex observation noise and larger separation scales.

\bibliographystyle{IEEEtran}
\bibliography{refs}

\begin{IEEEbiography}
[{\includegraphics[width=1in,height=1.25in,clip,
keepaspectratio]{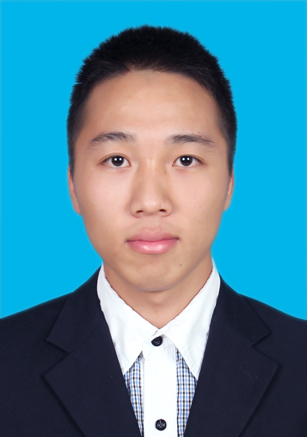}}]
{Fei Feng}
is currently a Ph.D. student at the School of Computer Science and Engineering, Nanjing University of Science and Technology, supervised by Prof. Xiangbo Shu. His research interests focus on object tracking and behavior recognition.
\vspace{-4mm}
\end{IEEEbiography}

\begin{IEEEbiography}
[{\includegraphics[width=1in,height=1.25in,clip,
keepaspectratio]{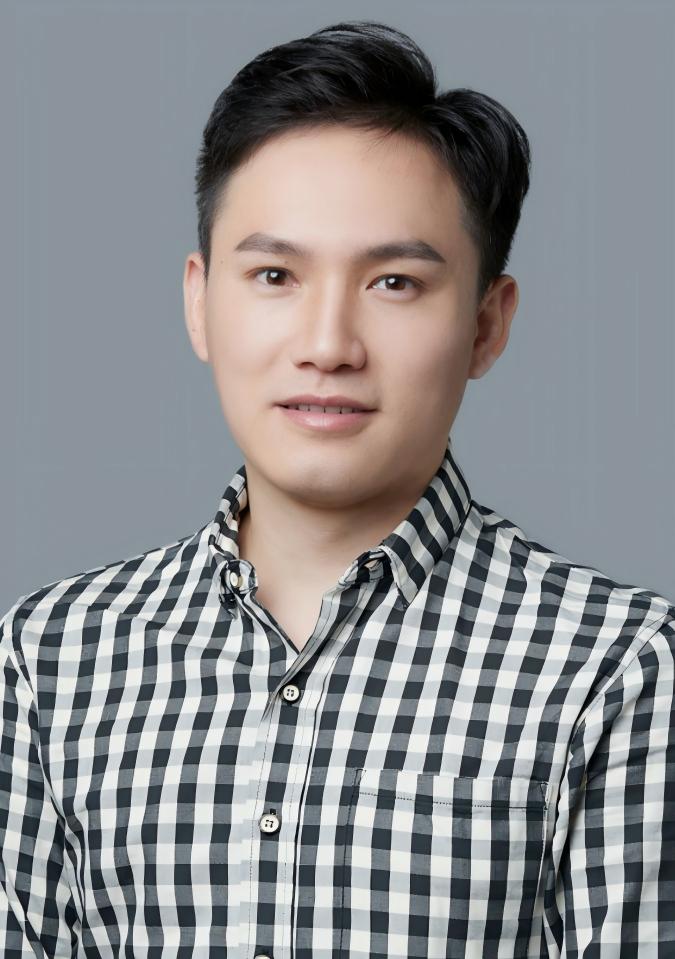}}]
{Xiangbo Shu}
is currently a Professor in School of Computer Science and Engineering, Nanjing University of Science and Technology, China. From 2014 to 2015, he worked as a visiting scholar in National University of Singapore, Singapore. His current research interests include Computer Vision, and Multimedia. He has authored over 100 journal and conference papers in these areas, including IEEE TPAMI, IEEE TNNLS, IEEE TIP, CVPR, ICCV, ECCV, and ACM MM, etc. He has received the Best Student Paper Award in MMM 2016, and the Best Paper Runner-up in ACM MM 2015. He has served as the editorial boards of
the IEEE TNNLS, the IEEE TIFS, and the IEEE TCSVT. He is also the Member of ACM, the Senior Member of CCF, and the Senior Member of IEEE.
\vspace{-4mm}
\end{IEEEbiography}

\begin{IEEEbiography}[{\includegraphics[width=1in,height=1.25in,clip,keepaspectratio]{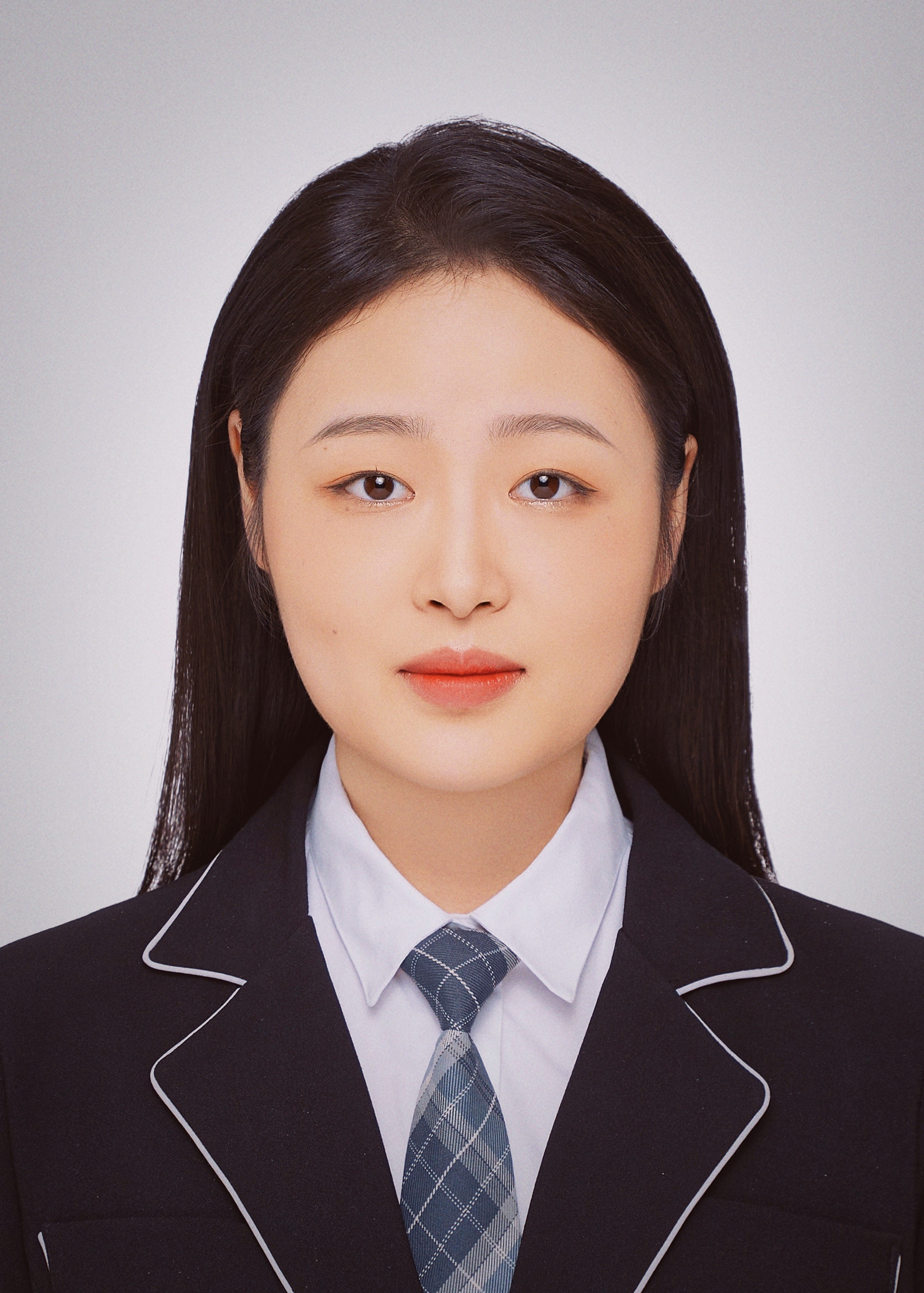}}]{Binqian~Xu} received the Ph.D. degree from the School of Computer Science and Engineering, Nanjing University of Science and Technology, China. She also served as a visiting scholar at the National University of Singapore. Her current research interests include Computer Vision and Deep Learning. She has authored several journal/conference papers in these areas, e.g., IEEE TPAMI, IEEE TIP, NeurIPS, ICCV, etc.
\vspace{-4mm}
\end{IEEEbiography}

\begin{IEEEbiography}
[{\includegraphics[width=1in,height=1.25in,clip,
keepaspectratio]{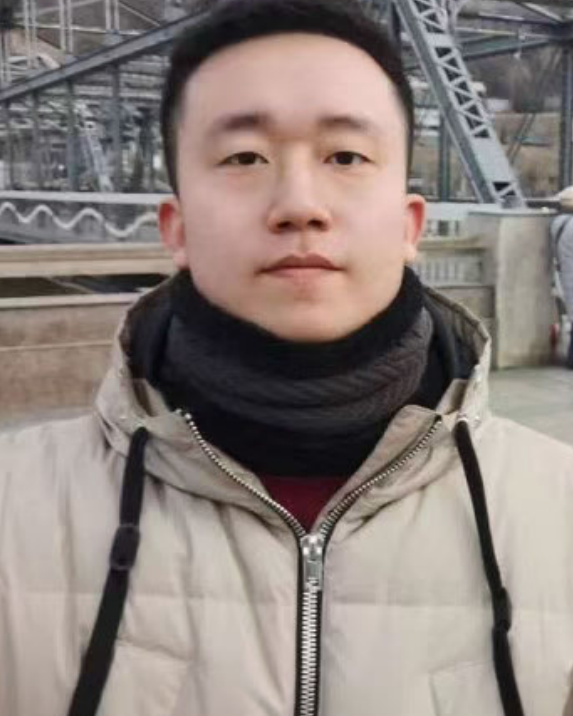}}]
{Boyang Li}
received the B.E. degree in mechanical design manufacture and automation from Tianjin University, Tianjin, China, in 2017, and the M.S. degree in biomedical engineering from the National Innovation Institute of Defense Technology, Academy of Military Sciences, Beijing, China, in 2020. He is currently pursuing the Ph.D. degree in information and communication engineering with the National University of Defense Technology (NUDT), Changsha, China.

His research interests include infrared small target detection, weakly supervised semantic segmentation, and deep learning.
\vspace{-4mm}
\end{IEEEbiography}

\begin{IEEEbiography}
[{\includegraphics[width=1in,height=1.25in,clip,
keepaspectratio]{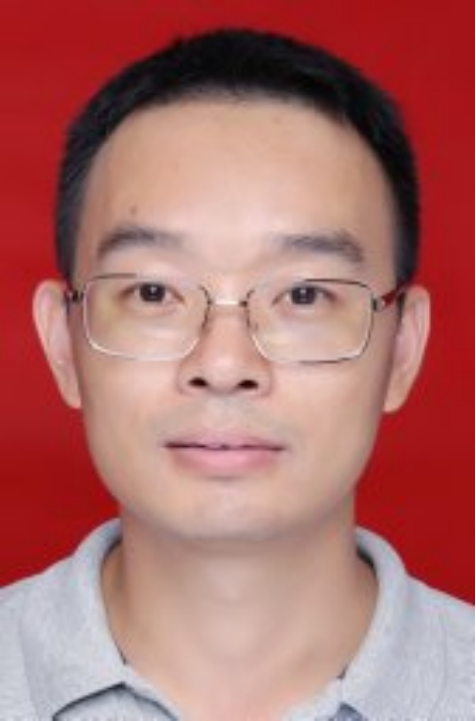}}]
{Weidong Sheng}
received the Ph.D. degree from the National University of Defense Technology (NUDT), Changsha, China, in 2011.

He is currently an Associate Professor with the College of Electronic Science and Technology, NUDT. His current research interests include image processing and data fusion.
\vspace{-4mm}
\end{IEEEbiography}


\begin{IEEEbiography}
[{\includegraphics[width=1in,height=1.25in,clip,
keepaspectratio]{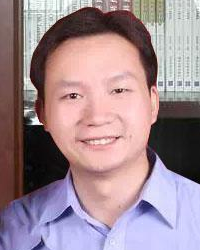}}]
{Kehua Guo} (M'13) received the Ph.D. degree in Computer Science and Technology from Nanjing University of Science and Technology, Nanjing, China, in 2008. He is currently a professor with Central South University, Changsha, China. He has served as a Guest Editor, Workshop Chair, Publicity Chair, Technical Program Committee Member, and Reviewer of international journals/conference proceedings. His research interests include artificial intelligence, big data, and image processing.
\vspace{-4mm}
\end{IEEEbiography}

\begin{IEEEbiography}
[{\includegraphics[width=1in,height=1.25in,clip,
keepaspectratio]{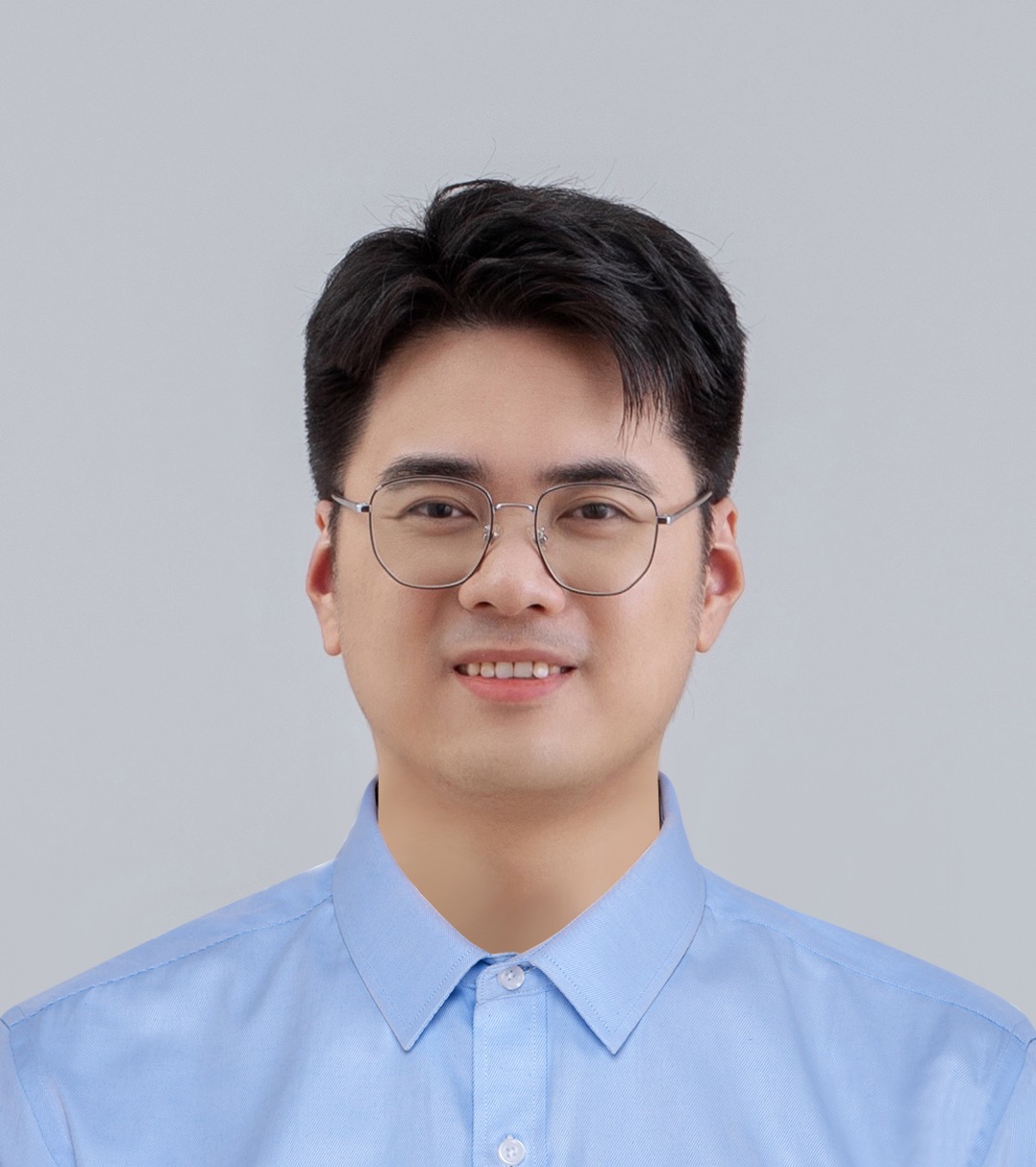}}]
{Yimian Dai}
(Member, IEEE) received the B.E. degree in information engineering and the Ph.D. degree in signal and information processing from Nanjing University of Aeronautics and Astronautics, Nanjing, China, in 2013 and 2020, respectively.From 2021 to 2024, he was a Postdoctoral Researcher with the School of Computer Science and Engineering, Nanjing University of Science and Technology, Nanjing, China. He is currently an Associate Professor with the College of Computer Science, Nankai University, Tianjin, China.
His research interests include computer vision, deep learning, and their applications in remote sensing.For more information, please visit the link (\href{https://grokcv.site/}{https://grokcv.site/}).
\vspace{-4mm}
\end{IEEEbiography}



\end{document}